%% file: main.tex
\pdfoutput=1
\documentclass[10pt,twocolumn,letterpaper]{article}
\usepackage[pagenumbers]{cvpr}
\input{preamble}
\usepackage[T1]{fontenc}
\usepackage[utf8]{inputenc}
\usepackage{graphicx}
\usepackage{amsmath,amssymb}
\usepackage{amsfonts}
\usepackage{booktabs}
\usepackage{xcolor}
\usepackage{colortbl}
\definecolor{oursTint}{HTML}{F6D08A}
\definecolor{bandTint}{HTML}{EEF1F5}
\definecolor{typeATint}{HTML}{EBF4FA}
\definecolor{typeABlue}{HTML}{00629B}
\definecolor{gainGreen}{HTML}{0F766E}
\definecolor{mutedText}{HTML}{64748B}
\usepackage{pifont}
\newcommand{\cmark}{\ding{51}}
\newcommand{\xmark}{\ding{55}}

\newcommand{\pizerofive}{$\pi_{0.5}$}
\newcommand{\pizero}{$\pi_{0}$}
\newcommand{\oursname}{WriteBack}

\definecolor{cvprblue}{rgb}{0.21,0.49,0.74}
\usepackage[pagebackref,breaklinks,colorlinks,allcolors=cvprblue]{hyperref}
\usepackage[capitalize,noabbrev]{cleveref}

\def\confName{ICCV}
\def\confYear{2027}

\title{Steering Frozen Vision-Language-Action Policies via Training-Free Instruction Write-Back}

\author{Yu-Fan Lin$^{1}$ \qquad Chih-Chung Hsu$^{2}$ \qquad Xin Li$^{1}$ \qquad Ming-Ching Chang$^{1}$\\
{\normalsize $^{1}$University at Albany, SUNY \qquad $^{2}$National Yang Ming Chiao Tung University}\\
{\tt\small \{ylin48, xli48, mchang2\}@albany.edu, chihchung@nycu.edu.tw}\\
{\small Project Page: \url{https://vanlinlin.github.io/instruction-writeback/}}}

\begin{document}
\maketitle
\hypersetup{pdftitle={Steering Frozen Vision-Language-Action Policies via Training-Free Instruction Write-Back}}
\hypersetup{pdfauthor={Yu-Fan Lin, Chih-Chung Hsu, Xin Li, Ming-Ching Chang}}

\begin{abstract}
\input{sec/abstract}
\end{abstract}

\input{sec/intro}
\input{sec/related}
\input{sec/diag}
\input{sec/method}
\input{sec/experiments}
\input{sec/conclusion}

\clearpage
{
    \small
    \bibliographystyle{ieeenat_fullname}
    \bibliography{refs}
}

\clearpage
\input{sec/appendix}
\input{sec/supp}
\end{document}

%% file: preamble.tex
\usepackage{cuted}

\usepackage{currfile}

\usepackage{caption}
\makeatletter
\@ifpackageloaded{lineno}{\ifdefined\IfFormatAtLeastTF\IfFormatAtLeastTF{2025-06-01}{%
  \@ifpackagelater{lineno}{2026/03/08}{}{\@ifpackagelater{lineno}{2026/02/16}{%
    \RemoveFromHook{build/column/before}[lineno]%
    \AddToHook{build/column/after}{%
      \setbox\@outputbox\vbox to\ht\@outputbox{%
        \boxmaxdepth\@maxdepth
        \protected@write\@auxout{}{%
          \string\def\string\@LN@column{\if@firstcolumn1\else2\fi}}%
        \unvbox\@outputbox}}%
  }{}}}{}\fi}{}
\makeatother

%% file: sec/abstract.tex
Vision-language-action (VLA) policies follow instructions reliably on training scenes. However, given a new instruction in a familiar scene, a frozen policy often starts toward the named object and drifts back to the side its training prior prefers in closed loop. On two mugs differing only in color, \pizerofive{} aims its first action at the named mug on every start, yet picks it in only half of episodes, failing on the same side as visual feedback overwhelms the language cue. Probing nine VLA families, we find two regimes: instruction-infused (Type~A) models carry language features into the image keys and values read by the action expert, while text-confined (Type~B) models do not. In Type~A models like \pizerofive{}, this visual cue is too weak to resist the prior. Leveraging this property, instruction write-back amplifies the differential signal in image keys and values attended by the action expert without retraining, masks, or action-space guidance. At every call, it writes the frozen model's own difference between the instruction and a neutral prompt back at a fixed norm, needing no competing prompt. On fresh held-out starts, it lifts named-mug picks from 50.8\% to 94.2\% (a same-size random direction does nothing), outperforms tuned action guidance and Pathway-Separated Guidance in paired runs, and doubles LIBERO-CF success (11.4\% to 22.8\%) at a 4.05-point cost on original LIBERO.

%% file: sec/intro.tex
\section{Introduction}
\label{sec:intro}

\input{sec/fig1}
Vision-language-action (VLA) policies such as \pizerofive{}~\cite{pi2025pi05} map camera views and an instruction to robot actions and complete most LIBERO tasks they were trained on~\cite{liu2023libero}. Users, however, often ask for something the scene alone does not decide. On an untrained referring scene built from LIBERO objects with a white and a red mug on the table, ``put the red mug on the plate'' names one of two objects the policy handles alike, and LIBERO-CF~\cite{liberocf} shows that VLAs in such settings tend to do what the scene suggests, not what the instruction says.

The words do reach the policy. \pizerofive{} encodes images and instruction as one prefix; its action expert reads the prefix's keys and values and outputs a short action chunk, which the robot executes before querying again. On our two-mug scenes, its first action chunk moves toward the named mug on every start we tested, and a linear probe decodes the named mug from its image tokens (accuracy 0.91, chance 0.5). Yet the policy ends on the named mug in only half of the episodes, and every failure ends on the same side of the table (\cref{fig:teaser}). We call this pull toward the side the policy favored in training its \emph{training prior}: the first step follows the instruction, the closed loop follows the prior. Probing studies report this gap across VLAs~\cite{jiang2026encoded,grant2026notall} but mostly stop at the diagnosis.

\begin{figure*}[t]
\centering
\includegraphics[width=\linewidth]{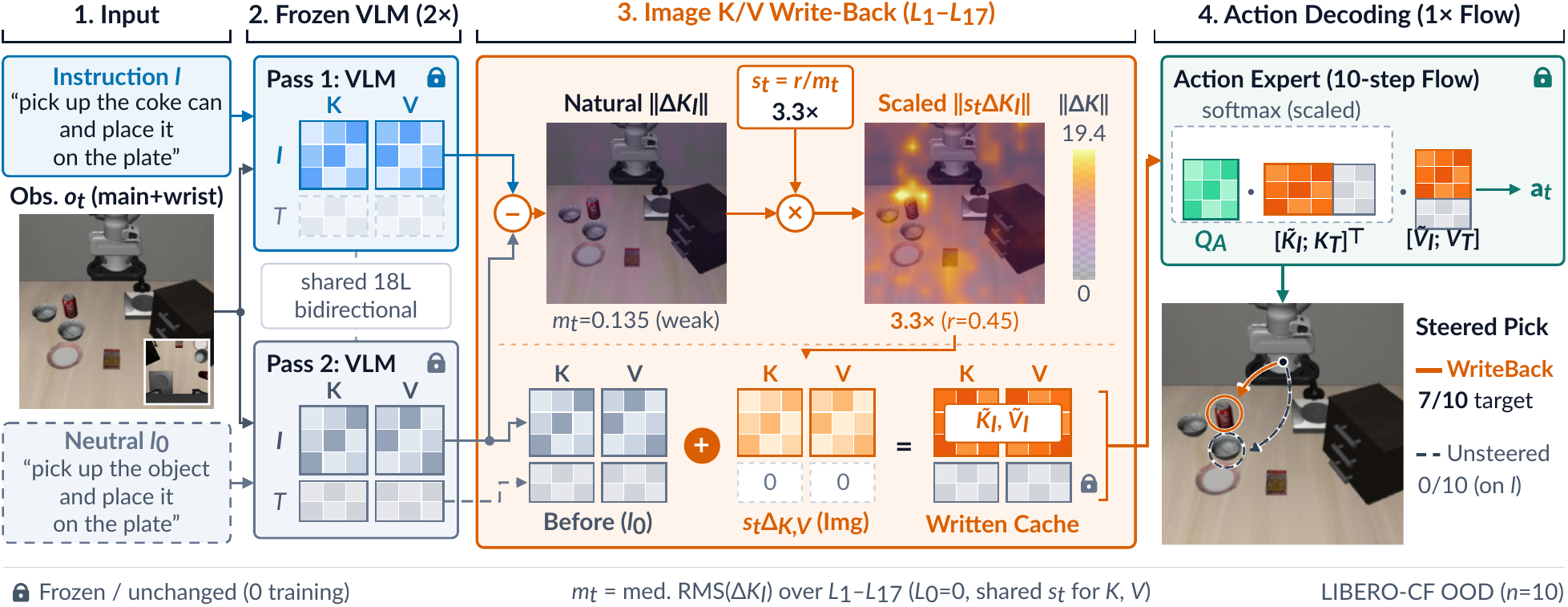}
\caption{\textbf{Overview of \oursname{}, a training-free inference-time intervention on the frozen prefix K/V cache.}
\textbf{(1)~Input:} Main/wrist RGB $o_t$ and referring prompt $l$ paired with neutral prompt $l_0$.
\textbf{(2)~Frozen VLM ($2\times$):} The 18-layer bidirectional PaliGemma prefix encodes $(o_t,l)$ and $(o_t,l_0)$ into image rows $\mathcal{I}$ and text rows $\mathcal{T}$.
\textbf{(3)~Image K/V Write-Back ($L_1$--$L_{17}$):} With $L_0$ unchanged ($\Delta{=}0$), we form $\Delta K_{\mathcal{I}}, \Delta V_{\mathcal{I}}$ across both cameras (main-camera $\|\Delta K_{\mathcal{I}}\|$ on $[0,19.4]$ p99.5 scale), rescale by $s_t{=}r/m_t$ ($m_t{=}0.135 \to 3.3\times$ at $r{=}0.45$, peaking on the red coke can), and write only into $K_{\mathcal{I}}(l_0), V_{\mathcal{I}}(l_0)$ with neutral text rows locked.
\textbf{(4)~Action Decoding ($1\times$ Flow):} The frozen 10-step flow expert cross-attends to $[\tilde{K}_{\mathcal{I}}; K_{\mathcal{T}}], [\tilde{V}_{\mathcal{I}}; V_{\mathcal{T}}]$, shifting this 7-object LIBERO-CF OOD task from $0/10$ (black-bowl prior) to $7/10$.}
\label{fig:method}
\end{figure*}

Existing fixes either fine-tune the policy or an auxiliary branch~\cite{liberocf,ji2026lds}, require object masks and competing prompts~\cite{ji2026lds}, or extrapolate output actions across two rollouts~\cite{liberocf,zhang2026psg} (\cref{sec:related}). Swapping in a stronger external VLM breaks feature alignment with the frozen action expert and requires retraining the full VLA. None directly amplifies the weak instruction signal already sitting inside a frozen backbone without extra training or masks.

We find that in \pizerofive{} the missing piece is magnitude. The expert-read image keys and values differ between instructions, but too weakly to resist the prior: swapping in the other instruction's K/V leaves the choice unchanged, while adding $4\times$ their difference flips nine of ten episodes. \emph{Instruction write-back} (\cref{sec:method}) fixes this with no training, ground truth, or competing prompt: at every call it takes the image K/V difference from a fixed \emph{neutral prompt} without referring words (``put the mug on the plate''), rescales it to a fixed norm ($r{=}0.45$), and adds it to the neutral pass ($m_t{=}0.068 \to 6.6\times$, shifting \cref{fig:teaser} from white at $t{=}65$ to red at $t{=}62$).

We test on color scenes (two mugs differing only in color) and object scenes (two groceries; \cref{tab:main}). On fresh held-out color starts in the native backbone, write-back raises frozen \pizerofive{} named-mug picks from 50.8\% to 94.2\% while keeping object-scene accuracy intact. On paired held-out starts, same-size random and neutral controls stay at chance, while write-back beats tuned action-space classifier-free guidance~\cite{liberocf} and Pathway-Separated Guidance (PSG)~\cite{zhang2026psg} by 17.5 points. With the same fixed $r{=}0.45$ on LIBERO-CF without training, it doubles three-suite average success (11.4\%$\to$22.8\%; \cref{tab:liberocf}).

Our contributions are threefold. 1)~\emph{A path measurement for frozen VLAs}: tracing an instruction from text tokens to expert-read image K/V, first action chunk, and closed loop to locate where control drops. 2)~\emph{Two VLA types and failure boundaries}: across 14 checkpoints spanning nine families (plus PaliGemma), \emph{instruction-infused} (Type~A) models encode instructions in image K/V while \emph{text-confined} (Type~B) models drop them; bidirectional attention is necessary not sufficient, training creates or erases Type~A, and image-token presence is necessary not sufficient for write-back. 3)~\emph{Instruction write-back} (\cref{fig:method}): a training-free fixed-norm intervention delivering the color-scene and LIBERO-CF gains above at a 4.05-point cost on the four original LIBERO suites.

%% file: sec/fig1.tex
\begin{figure}[t]
\centering
\includegraphics[width=\linewidth]{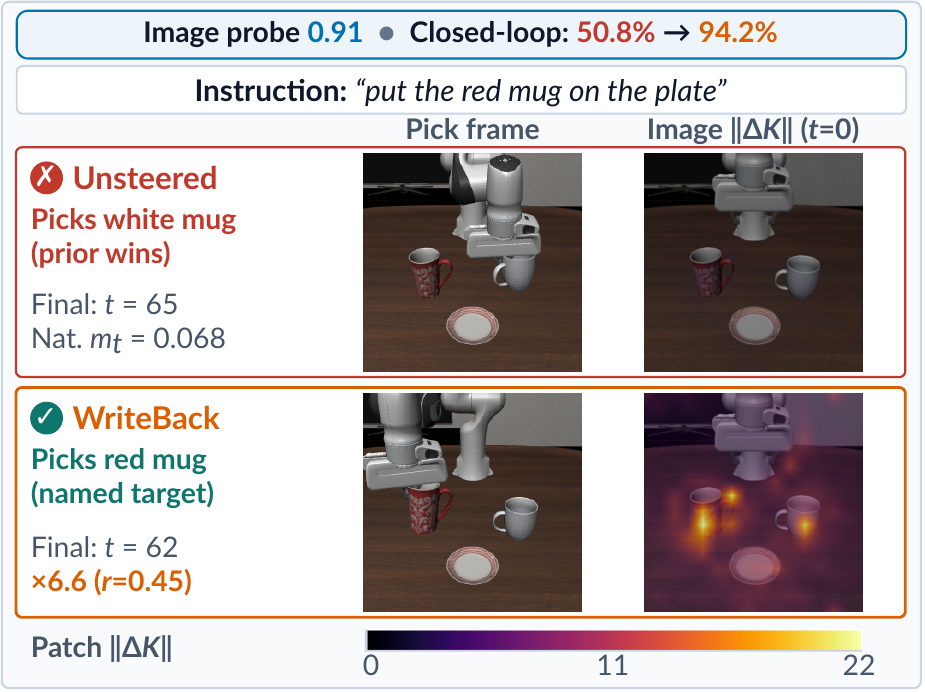}
\caption{\textbf{A frozen VLA encodes the instruction in its image keys too weakly to resist its prior.}
Unsteered \pizerofive{} picks the white mug under weak $\|\Delta K\|$; training-free \oursname{} ($r{=}0.45$) amplifies it to pick the named red mug (50.8\%$\to$94.2\%).}
\label{fig:teaser}
\end{figure}

%% file: sec/related.tex
\section{Related Work}
\label{sec:related}

\paragraph{Language following in VLAs.}
VLAs such as \pizero{}~\cite{black2024pi0}, \pizerofive{}~\cite{pi2025pi05}, and SmolVLA~\cite{shukor2025smolvla} pair a pretrained VLM with an action head and are usually tested where the scene already implies the goal~\cite{liu2023libero}.
Benchmarks show they follow scene priors over conflicting instructions~\cite{liberocf,guo2026robofollow,fei2025liberoplus,hou2026langgap} and barely react to corrupted text~\cite{zhou2025liberopro}; existing fixes fine-tune the policy~\cite{hou2026langgap} or connector~\cite{kurihara2026meaning}, train a vision-only branch, or guide output actions~\cite{liberocf}.
We study the minimal conflict---two objects distinguished only by referring words---and fix it in a frozen policy.

\paragraph{Reading instructions inside VLAs.}
Probing and tracing show instructions remain linearly decodable inside VLAs even when actions ignore them~\cite{jiang2026encoded,grant2026notall,shi2026vlatrace}, as in VLMs~\cite{liu2025seeing}; for video world action models, Ji et al.~\cite{ji2026lds} likewise separate decodability from control, adding auxiliary linear-head training (LDS) while their training-free edits require competing instructions and object masks.
Grant et al.~\cite[App.~G]{grant2026notall} also apply a training-free edit inside \pizerofive{}, but to recover the task performed under an empty instruction rather than to overcome a training prior when a referring instruction is already given.
We instead act on frozen VLA image keys and values with zero training, zero masks, and one generic neutral prompt, using where the instruction difference persists to choose where and how strongly to write.

\begin{figure}[t]
\centering
\includegraphics[width=\linewidth]{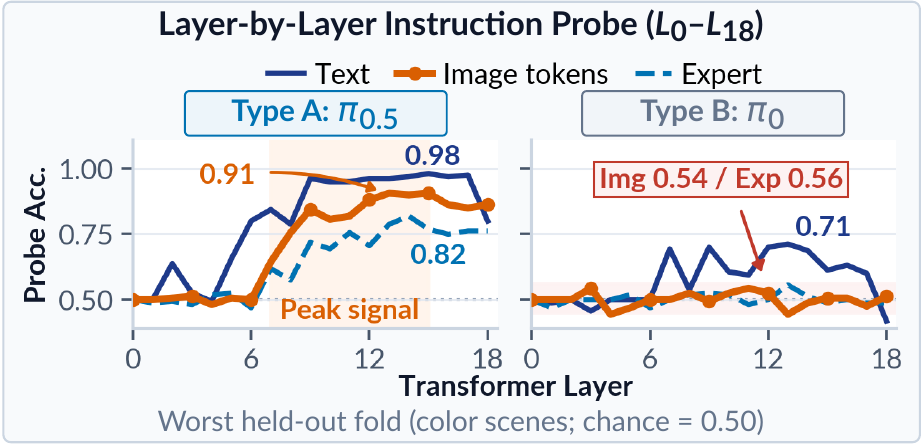}
\caption{\textbf{Layer-wise probes ($L_0$--$L_{18}$) separate Type~A \pizerofive{} from Type~B \pizero{}.} Worst held-out fold accuracy on color scenes: image tokens decode the mug in \pizerofive{} (0.91) vs.\ chance in \pizero{} (0.54).}
\label{fig:probe}
\end{figure}

\paragraph{Inference-time steering and guidance.}
Classifier-free guidance~\cite{ho2022cfg} and VLA variants~\cite{liberocf,hong2026derail} extrapolate outputs across two conditions; activation and KV steering add contrastive directions in language~\cite{panickssery2023caa,stolfo2024instr,belitsky2025kv} or VLM streams~\cite{liu2024latent}.
Robot policies have also been steered via interpretable directions~\cite{haon2025mech,swann2026sae}, prompts~\cite{jeong2026whattosay}, observations~\cite{hancock2024runtime}, attention~\cite{zhang2026igar}, and sampling guidance~\cite{zhan2026stable,wang2024itps,liu2026vls}.
Recent test-time spatial steering still needs external targets or offline training: RegiSteer~\cite{bilecen2026registeer} optimizes vision-register residuals via differentiable kinematics ($\sim$177\,ms/step), and CDS~\cite{gokmen2026cds} learns an offline 64-D flow dictionary queried by clicks or a VLM; ours is pure-language and forward-only.
Concurrent PSG~\cite{zhang2026psg} guides output velocity in frozen \pizerofive{} via noun-masked image attention.
Unlike fixed, spatially supervised, or output-space edits, we recompute the policy's prefix difference each call and write it directly into expert-read image K/V (\cref{app:relation}).\footnote{Baseline comparisons are frozen as of December 3, 2026, and literature citations through January 1, 2027.}

%% file: sec/diag.tex
\section{The Instruction Reaches the Policy but Loses to the Prior}
\label{sec:diag}
\label{sec:formulation}

\paragraph{Setting.}
\label{sec:formulation:setting}
Each scene contains two objects handled identically by the policy (e.g., a white and a red mug) and two instructions $l_a, l_b$ differing only in the referring words, so only the instruction selects the target.
The policy $\pi(a \mid o, l)$ is frozen and the target is unknown at test time.
Over episodes from fixed initial states, we record how often it picks the named object, the other object, or neither; a fixed spatial preference scores 50\%.
We construct ten scenes from native LIBERO assets~\cite{liu2023libero}: six color scenes pairing two mugs differing only in color (\texttt{porcelain\_mug}, \texttt{white\_yellow\_mug}, \texttt{red\_coffee\_mug}---all seen in LIBERO-10 scenes, with the white and yellow-and-white mugs as targets and the red mug as a non-target distractor) in an unseen symmetric two-mug tabletop layout with isolated color-referring prompts, and four object scenes pairing two LIBERO-Object groceries (\cref{supp:neutral}), each with one instruction per object and a neutral prompt fitting both.
Open-loop measurements use initial states 0--39; closed-loop runs use disjoint development and test splits (\cref{supp:inits}).
We evaluate \pizerofive{}~\cite{pi2025pi05}, \pizero{}~\cite{black2024pi0}, two public SmolVLA checkpoints~\cite{shukor2025smolvla}, and MolmoAct2~\cite{fang2026molmoact2}; we reproduce published LIBERO-Object success for \pizerofive{} (97.0\%) and \pizero{} (96.4\%), but not SmolVLA (66.6--74.0\% vs.\ 96\%).

\begin{table}[t]
\centering
\caption{\textbf{Where the instruction is lost} (color scenes). Probe: worst held-out fold balanced accuracy of a 2-class logistic-regression classifier predicting target side (chance 0.50). Attn.: color-word attention shift toward named mug. 1st: first-chunk alignment. Cls.: unsteered named-object rate. Highlighted row: sole Type~A model (image K/V carries instruction difference; \cref{sec:diag:family}). $^\dagger$Exploratory (task-token probe). --: unmeasured.}
\label{tab:family}
\footnotesize
\setlength{\tabcolsep}{3.2pt}
\setlength{\aboverulesep}{0pt}\setlength{\belowrulesep}{0pt}\renewcommand{\arraystretch}{1.20}
\resizebox{\linewidth}{!}{%
\begin{tabular}{lccccccc}
\toprule
\rowcolor{bandTint} & \multicolumn{3}{c}{Probe} & & & & \\
\cmidrule(lr){2-4}
\rowcolor{bandTint} Model & Txt & Img & Exp & Attn. & 1st & Cls. & Type \\
\midrule
\rowcolor{oursTint} \textbf{\pizerofive{}} & 0.98 & \textbf{0.91} & 0.82 & $\mathbf{+0.090}$ & \textbf{1.000} & 0.500 & \textbf{A} \\
\pizero{} & 0.71 & 0.54 & 0.56 & -- & 0.483 & 0.500 & \textcolor{mutedText}{B} \\
SmolVLA (frz.) & 0.72 & 0.54 & 0.61 & $0.000$ & 0.521 & 0.333 & \textcolor{mutedText}{B} \\
SmolVLA (tun.) & 0.66 & 0.51 & 0.57 & $-0.001$ & 0.500 & -- & \textcolor{mutedText}{B} \\
MolmoAct2$^\dagger$ & 1.00 & 0.50 & 1.00 & $+0.023$ & 1.000 & 0.783 & \textcolor{mutedText}{B} \\
\bottomrule
\end{tabular}}
\end{table}

\paragraph{The instruction's path to the action.}
\label{sec:formulation:path}
In these VLAs, images and instruction form one VLM prefix read by an action head; in \pizerofive{} the prefix is bidirectional and the expert attends at every layer $\ell$ to prefix $K_\ell, V_\ell$.
The instruction reaches actions through text tokens, image tokens, expert-read K/V, first action chunk, and closed-loop execution.
At each stage we measure $d_h(o; l, l') = h(o, l) - h(o, l')$ on identical views (held-out linear probe, attention shift, first action, closed-loop pick).
When it persists into expert-read K/V yet closed-loop execution follows the prior, amplifying it is a candidate fix; when absent from image tokens (guaranteed when images precede text under a causal mask; \cref{app:path}), nothing exists there to amplify.

\paragraph{Evidence in \pizerofive{}.}
\label{sec:diag:pi05}
Across input embeddings $L_0$ and transformer layers $L_1$--$L_{18}$ (\cref{fig:probe}), a supervised 2-class logistic-regression probe classifying the target's side decodes the named mug from text tokens (0.98), image tokens (0.91), and the action expert (0.82; worst held-out fold balanced accuracy at best layer, chance 0.50), and color-word attention shifts toward the named mug (\cref{tab:family}).
The first action chunk moves toward the named mug on all 240 probed color states, yet closed-loop rollouts always take the same side (50.0\%), even when repeating or capitalizing the color word.
The signal is too weak, not missing: keeping text K/V fixed, copying the other prompt's image K/V leaves choices unchanged (50.0\%), while $4\times$ amplification flips 93.3\% of episodes (5.8\% empty) and $16\times$ overshoots to 72.5\% empty (87/120; \cref{fig:supp-site,supp:site}).
All-layer image residual writes also shift picks at $4\times$ (78.3\%) but stall earlier (21.7\% empty at $4\times$, 95.8\% at $16\times$); a privileged target-signed class-mean K/V reference reaches 60.8\% at $\times 4^*$ and 94.2\% at $\times 16^*$ (\cref{fig:supp-site}).

\paragraph{Other families and where Type~A appears.}
\label{sec:diag:family}
In \pizero{} (text 0.71, image 0.54, expert 0.56; \cref{fig:probe}) and both SmolVLA checkpoints, text tokens carry the target (0.66--0.72), but image tokens sit near chance (0.51--0.54), first actions are unbiased (48.3\%--52.1\%), and SmolVLA attention does not shift---showing bidirectional prefix attention allows, but does not ensure, image-token encoding.
In MolmoAct2, causal masking keeps image tokens independent of text (0.50 at every layer), yet it follows instructions in 78.3\% of color episodes via its text stream (exploratory).
We call a model \emph{instruction-infused} (Type~A) when image K/V carries the instruction difference (\pizerofive{}) and \emph{text-confined} (Type~B) otherwise (\cref{fig:qual}(a)).
Extending this probe across 14 VLA checkpoints spanning nine families plus the PaliGemma backbone (\cref{app:typeA}) shows how type~A arises and disappears: before robot training, PaliGemma's bidirectional image tokens read only 0.60; robot pretraining creates type~A in both \pizero{}~base (0.75) and \pizerofive{}~base (0.98), yet LIBERO fine-tuning erases it in \pizero{} (0.55) while preserving it in \pizerofive{} (0.92).
Task fine-tuning alone can also create strong type~A (AlphaBrain fine-tuned directly from PaliGemma reads 0.99; X-VLA reads 0.96), whereas LoRA-bidirectional OpenVLA-OFT (0.66) and blockwise-causal UD-VLA (0.56) form only weak type~A, and GR00T~N1.7~\cite{gr00tn1_2025} exhibits a within-model Type~B$\to$A transition across its four bidirectional \texttt{vl\_self\_attention} layers (exact 0.50 before vs.\ 0.76 worst-fold peak at $L_2$).
Thus, bidirectional attention is necessary to carry the instruction in image K/V, but whether the signal persists depends on training and fine-tuning.

%% file: sec/method.tex
\section{Instruction Write-Back}
\label{sec:method}

\begin{figure}[t]
\centering
\includegraphics[width=\linewidth]{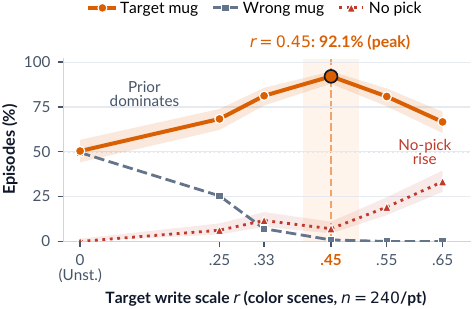}
\caption{\textbf{Fixed-norm write-back has a peaked dose window.} Held-out outcome split on 20 fresh color states ($n{=}240$/pt, inits 80--99, 95\% Wilson bands): picking the named Target mug peaks at $r{=}0.45$ ($92.1\%$ vs.\ $50.4\%$ unsteered), with Wrong mug picks dominating below and No pick rising above.}
\label{fig:evidence}
\end{figure}

\Cref{sec:diag} shows that \pizerofive{} encodes the instruction in the image keys and values read by the action expert, but too weakly to hold in closed loop.
The prior is a preference between two candidates, not a reach limit: with a single mug on the non-preferred side, \pizerofive{} picks it up in 87\% of episodes.
We therefore keep the policy frozen and amplify that difference at every call (\cref{fig:method}).

\begin{table*}[t]
\centering
\caption{\textbf{Writing back its own instruction signal makes \pizerofive{} pick the named object.} Named / other / nothing (\%); color: 120 eps, object: 80 eps. Compare within each split block. $^\dagger$Clean joint native variant; paired 95\% CIs vs.\ \oursname{} cross zero (\cref{app:main}). $^\ddagger$Paired PSG run on inits 60--69 (\oursname{}: 91.7/0.0/8.3 color, 78.8/15.0/6.3 object; unsteered: 50.0/50.0/0.0, 82.5/15.0/2.5).}
\label{tab:main}
\small
\setlength{\aboverulesep}{0pt}\setlength{\belowrulesep}{0pt}\renewcommand{\arraystretch}{1.18}
\resizebox{\linewidth}{!}{%
\begin{tabular}{llcc}
\toprule
\rowcolor{bandTint} Method & Extra information & Color & Object \\
\midrule
\rowcolor{bandTint} \multicolumn{4}{l}{\emph{Fresh held-out states (official native engine, inits 70--79)}} \\
Unsteered (original instruction) & -- & 50.8 / 49.2 / 0.0 & 85.0 / 13.8 / 1.3 \\
\rowcolor{oursTint} \textbf{\oursname{}} ($r{=}0.45$) & neutral prompt & \textbf{94.2} / 0.0 / 5.8 & 86.3 / 12.5 / 1.3 \\
\oursname{} + soft usage gate (ablation) & neutral prompt & 90.0 / 0.8 / 9.2 & 90.0 / 8.8 / 1.3 \\
PSG + \oursname{} (clean joint)$^\dagger$ & neutral prompt + noun mask & 90.0 / 0.0 / 10.0 & 93.8 / 1.3 / 5.0 \\
\midrule
\rowcolor{bandTint} \multicolumn{4}{l}{\emph{Held-out states, controls \& paired baseline runs (inits 60--69)}} \\
Unsteered / Neutral prompt / Same-size random & -- / neutral / neutral & 50.0 / 50.0 / 0.0 & 83.8;\,50.0;\,50.0\,$^{\mathsection}$ \\
\rowcolor{oursTint} \textbf{\oursname{}} ($r{=}0.45$, controls run) & neutral prompt & \textbf{89.2} / 0.0 / 10.8 & 83.8 / 13.8 / 2.5 \\
Action guidance~\cite{liberocf}, empty ($w{=}1.5$) / other ($w{=}3$) & -- / other instruction & 60.0 / 74.2\,$^{\mathparagraph}$ & 85.0 / 70.0\,$^{\mathparagraph}$ \\
Final-chunk guidance~\cite{liberocf}, empty / other ($w{=}0.5$) & -- / other instruction & 51.7 / 52.5\,$^{\mathparagraph}$ & 86.3 / 80.0\,$^{\mathparagraph}$ \\
PSG~\cite{zhang2026psg}, default ($a{=}5$) / dev-tuned ($a{=}10$)$^\ddagger$ & noun mask & 70.8 / 74.2\,$^{\mathparagraph}$ & 85.0 / 81.3\,$^{\mathparagraph}$ \\
\rowcolor{oursTint} \textbf{\oursname{}} ($r{=}0.45$, paired guidance run) & neutral prompt & \textbf{91.7} / 0.0 / 8.3 & 81.3 / 13.8 / 5.0 \\
\midrule
\rowcolor{bandTint} \multicolumn{4}{l}{\emph{Development states (inits 50--59)}} \\
Prompt rewrite (repeat / capitalize) & -- & 50.0 / 50.0 / 0.0 & -- \\
Ground-truth-signed direction & target location & 94.2 / 5.0 / 0.8 & -- \\
\rowcolor{oursTint} \oursname{} ($r{=}0.45$) & neutral prompt & 94.2 / 0.0 / 5.8 & 83.8 / 11.3 / 5.0 \\
\bottomrule
\end{tabular}}
\vspace{1pt}
{\footnotesize $^{\mathsection}$Named rate for Unsteered;\,Neutral;\,Random on object scenes (full breakdowns in \cref{app:main}). $^{\mathparagraph}$Named rate for the two variants listed in column~1; full named / other / nothing splits in \cref{app:main}.}
\end{table*}

\paragraph{The policy's own difference.}
The expert attends at every layer $\ell$ to prefix keys $K_\ell$ and values $V_\ell$, and we edit only image-token rows $\mathcal{I}$.
To isolate the referring signal without knowing the target, a neutral prompt $l_0$ replaces the referring noun phrase with the most specific shared description (e.g., ``put the white mug on the plate'' $\to$ ``put the mug on the plate''; hand-written per instruction, \cref{supp:neutral}), using only what the candidates share.
At each call we run the prefix twice on the same observation $o$ and take the image-token difference:
\begin{equation}
\begin{aligned}
\Delta^{K}_{\ell} &= K_\ell(o, l)_{\mathcal{I}} - K_\ell(o, l_0)_{\mathcal{I}}, \\
\Delta^{V}_{\ell} &= V_\ell(o, l)_{\mathcal{I}} - V_\ell(o, l_0)_{\mathcal{I}} .
\end{aligned}
\label{eq:delta}
\end{equation}

\paragraph{Writing it back.}
The expert then runs on the neutral pass with edited image rows at every layer,
\begin{equation}
\begin{aligned}
\tilde K_{\ell,\mathcal{I}} &= K_\ell(o, l_0)_{\mathcal{I}} + s_t\,\Delta^{K}_{\ell}, \\
\tilde V_{\ell,\mathcal{I}} &= V_\ell(o, l_0)_{\mathcal{I}} + s_t\,\Delta^{V}_{\ell},
\end{aligned}
\label{eq:write}
\end{equation}
leaving text keys and values unchanged so the instruction enters solely through the write.

\paragraph{How much and when.}
Because natural difference norms vary across scenes, a fixed multiplier overshoots object scenes (\cref{supp:dose}).
We instead fix the absolute write size: let $m_t$ be the median over layers $\ell \ge 1$ of the RMS of $\Delta^{K}_{\ell}$ across image tokens and head dimensions ($\Delta^{K}_{0}{=}0$ before bidirectional attention).
Setting $s_t = r / m_t$ (uncapped, shared by $K,V$) gives the median layer RMS shift $r$ each call (\cref{fig:method}), forming a peaked window around $r{=}0.45$ (\cref{fig:evidence}).
Because the prior acts at every step---first-call-only writes collapse to 12/60 on the non-preferred side vs.\ 49/60 every-call (\cref{sec:exp:ablation,app:failure})---we inject \cref{eq:write} inside the native backbone at every call with $r{=}0.45$ (median $s_t$: $6.7\times$ color, $2.6\times$ object, $2.8\times$ standard LIBERO; \cref{app:cost}); adaptive velocity gating gave no net benefit (\cref{sec:exp:ablation}).

\paragraph{Controls and write site.}
\label{sec:method:where}
Setting $s_t{=}0$ recovers the neutral prompt; replacing $\Delta_\ell$ with per-layer RMS-matched Gaussian noise gives the same-size random control; replacing it with a target-signed mean difference from separate observations gives a privileged reference.
While both image and text K/V carry the instruction in \pizerofive{}, writing into image K/V moves closed-loop picks substantially further than text-only or residual-stream edits without early overshoot (\cref{sec:diag:pi05,supp:site}), so we write all-layer image K/V.
Type-B models have no image-token signal to amplify, and SmolVLA text-stream writes failed in closed loop (\cref{app:typeB}), so we restrict the method to type-A models. \Cref{app:relation} details how \oursname{} contrasts with action guidance, KV steering, and~\cite[App.~G]{grant2026notall}.

%% file: sec/experiments.tex
\section{Experiments}
\label{sec:exp}

Unless stated otherwise, we report named-object pick rates on paired initial states and mark a difference significant when its 95\% paired-bootstrap CI excludes zero (Bonferroni-corrected where pre-registered; repeat-run and cross-GPU variance details in \cref{supp:stats}).

\subsection{Steering \pizerofive{} on two-object scenes}
\label{sec:exp:main}

\paragraph{Setup.}
We test on the ten scenes of \cref{sec:diag} (120 color, 80 object eps); no weights are trained, and $r{=}0.45$, scaling, site, and schedule were fixed on dev states (inits 40--59).
We evaluate \emph{fresh held-out states} (inits 70--79) inside the official native \texttt{PaliGemma.llm} pass (avoiding an earlier loop's 0.77\% bf16 gap), and a \emph{paired baseline split} (inits 60--69) against controls (unsteered, neutral, same-size random; prompt rewrites on dev 50--59), action guidance~\cite{liberocf} ($v{=}v_l{+}w(v_l{-}v_{\text{neg}})$, dev-tuned $w$; \cref{app:cfg}), and PSG~\cite{zhang2026psg} at default ($a{=}5, b{=}1$) and dev-tuned ($a{=}10, b{=}1$) weights.

\begin{table}[t]
\centering
\caption{\textbf{LIBERO-CF across Spatial, Object, and OOD suites (\pizerofive{}, 40 tasks, 2,000 eps/cond.).} Instructed Success/Grounding (\%, unweighted Avg; 15/10/15 tasks). Bold: better paired method. $^\ast$From~\cite{liberocf}; $^\dagger$from~\cite{zhang2026psg} (unpaired reference; omits Grounding). $^\ddagger$Trains vision policy; others training-free (\cref{app:liberocf}).}
\label{tab:liberocf}
\footnotesize
\setlength{\tabcolsep}{2.4pt}
\setlength{\aboverulesep}{0pt}\setlength{\belowrulesep}{0pt}\renewcommand{\arraystretch}{1.14}
\resizebox{\linewidth}{!}{%
\begin{tabular}{lcccc}
\toprule
\rowcolor{bandTint} Method & Spat. & Obj. & OOD & Avg \\
\midrule
Unsteered$^\ast$ & 24.4/39.3 & 5.8/11.4 & 6.9/20.7 & 12.4/23.8 \\
TF-CAG$^\ast$ & 27.3/52.0 & 9.2/24.6 & 9.9/24.8 & 15.5/33.8 \\
VA-CAG$^{\ast\ddagger}$ & 31.6/50.7 & 18.0/34.0 & 10.3/36.4 & 20.0/40.4 \\
Unsteered$^\dagger$ & 24.7/-- & 5.6/-- & 6.5/-- & 12.3/-- \\
PSG$^\dagger$ & 30.9/-- & 12.8/-- & 10.8/-- & 18.2/-- \\
\midrule
Unsteered (repr.) & 23.1/38.5 & 4.8/10.8 & 6.3/20.5 & 11.4/23.3 \\
\rowcolor{oursTint} \textbf{\oursname{}} & \textbf{30.4}/45.1 & \textbf{16.0}/27.6 & \textbf{22.1}/43.9 & \textbf{22.8}/38.8 \\
\bottomrule
\end{tabular}}
\end{table}

\paragraph{Results.}
On fresh held-out states (\cref{tab:main}, top block), \oursname{} ($r{=}0.45$) lifts color-scene picks from 50.8\% to 94.2\% ($+43.3$ points, 0 wrong picks and 7 empty episodes of 120) while preserving object-scene accuracy (85.0\% $\to$ 86.3\%; 91.0\% overall).
As an ablation, a clean native PSG+\oursname{} combination reaches 90.0\% on color and 93.8\% on object scenes (91.5\% overall, CIs vs.\ \oursname{} crossing zero; \cref{app:main}); we keep \oursname{} standalone as our main method to avoid noun-parsing masks and extra action-head passes.
On paired baselines (\cref{tab:main}, middle), all non-instruction controls---unsteered, neutral prompt, and same-size random---stay at 50.0\% on color, confirming the gain comes from instruction direction rather than perturbation norm.
In paired runs, \oursname{} hits 89.2\% (91.7\% in paired guidance runs), significantly beating dev-tuned other-instruction guidance (74.2\%), empty-negative guidance (60.0\%), final-chunk guidance (51.7\%--52.5\%), default PSG (70.8\%), and dev-tuned PSG (74.2\%) on identical states and flow noise (\cref{app:main}).
Across both held-out splits, every \oursname{} color failure is an empty episode (0 wrong of 240), whereas equal-norm random writes never stall, showing overly strong instruction-direction writes halt grasping rather than reverting to the prior (\cref{app:failure}).
On object scenes (78.8\%--85.0\% unsteered), \oursname{} matches unsteered, guidance, and PSG; gains concentrate where the prior is positional.

\subsection{LIBERO-CF}
\label{sec:exp:liberocf}

\begin{figure*}[t]
\centering
\includegraphics[width=\linewidth]{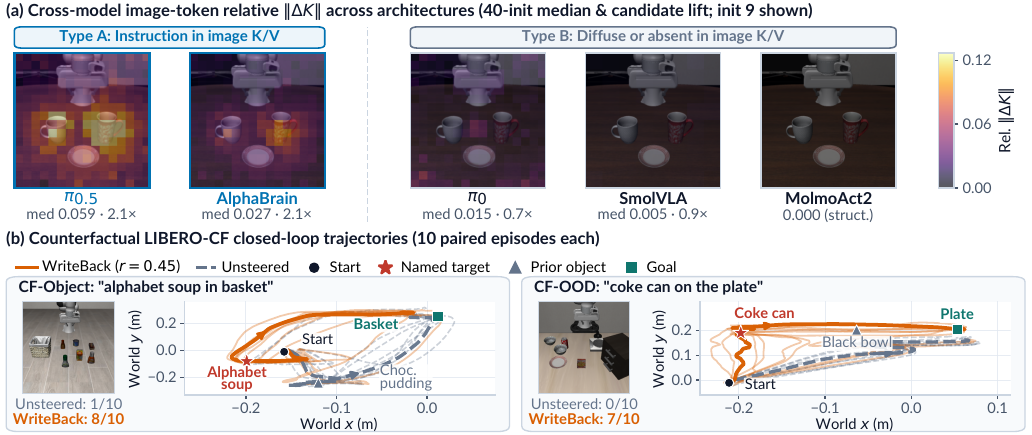}
\caption{\textbf{Cross-model image-key heatmaps separate Type~A from Type~B VLAs, and \oursname{} redirects LIBERO-CF rollouts.}
(a)~Layer-averaged relative image-token $\|\Delta K\|/\|K\|$ between competing color prompts on $[0, 0.127]$ (init~9; labels: 40-init median and candidate-mask vs.\ background lift). Type~A (\pizerofive{}: $0.059$, $2.1\times$; AlphaBrain: $0.027$, $2.1\times$) localizes on the mugs; Type~B is diffuse (\pizero{}: $0.015$, $0.7\times$; SmolVLA: $0.005$, $0.9\times$) or zero (MolmoAct2: $0.000$).
(b)~Top-down $(x,y)$ trajectories over 10 paired episodes on CF-Object (``alphabet soup'', $1/10 \to 8/10$) and CF-OOD (``coke can'', $0/10 \to 7/10$): unsteered (dashed) drifts to the prior, while \oursname{} ($r{=}0.45$, orange) reaches the named target.}
\label{fig:qual}
\end{figure*}

LIBERO-CF~\cite{liberocf} pairs LIBERO scenes with untrained instructions, so the prior is the original training task rather than a left--right bias. Applying the exact same untuned $r{=}0.45$ across all three suites (40 tasks, 2,000 episodes/condition; neutral prompts written beforehand), \oursname{} improves every suite: Spatial 23.1\%$\to$30.4\% ($+7.3$ points), Object 4.8\%$\to$16.0\% ($+11.2$), and OOD 6.3\%$\to$22.1\% ($+15.9$), doubling three-suite average success (11.4\%$\to$22.8\%) and lifting grounding from 23.3\% to 38.8\% while suppressing original-task habits (all paired CIs exclude zero; \cref{tab:liberocf,app:liberocf}).
Unsteered reproductions match published baselines within 1.3 points; against unpaired published numbers~\cite{liberocf,zhang2026psg} (reference only), \oursname{} is competitive on Spatial and Object and especially strong on OOD objects where prior training-free guidance stays near 10\%.
\Cref{fig:qual}(b) visualizes this redirection across 10 paired trajectories on CF-Object (``alphabet soup'', $1/10 \to 8/10$) and CF-OOD (``coke can'', $0/10 \to 7/10$): unsteered rollouts curve toward the prior object (pudding or black bowl), while \oursname{} steers directly to the named target.
Where a counterfactual task needs an unlearned skill (e.g., ramekin, butter, milk, bbq-sauce), neither unsteered \pizerofive{} nor \oursname{} succeeds, confirming steering amplifies existing skills rather than creating new ones (\cref{app:liberocf}).

\begin{table}[t]
\centering
\caption{\textbf{Ablations on color scenes (\pizerofive{}).} Named-object rate (\%); one choice varied/row. Compare within each split (40--59 dev, 60--69 held-out; \cref{app:dose}).}
\label{tab:ablation}
\scriptsize
\setlength{\tabcolsep}{3.0pt}
\setlength{\aboverulesep}{0pt}\setlength{\belowrulesep}{0pt}\renewcommand{\arraystretch}{1.06}
\resizebox{\linewidth}{!}{%
\begin{tabular}{llcc}
\toprule
\rowcolor{bandTint} Choice & Variant & Named & Inits \\
\midrule
Where & residual stream, layer 10 only (GT sign) & 50.0 & 40--49 \\
      & residual stream, every layer ($\times 4$) & 78.3 & 40--49 \\
      & late-layer image values only ($r$ / $2r$) & 67.5 / 75.8 & 50--59 \\
      & \cellcolor{oursTint}\textbf{all-layer image keys and values} & \cellcolor{oursTint}\textbf{94.2} & \cellcolor{oursTint}50--59 \\
\midrule
When  & first call only & 59.2 & 60--69 \\
      & \cellcolor{oursTint}\textbf{every call} & \cellcolor{oursTint}\textbf{85.8} & \cellcolor{oursTint}60--69 \\
\midrule
How much & copy other instruction ($\times 1$) & 50.0 & 40--49 \\
         & $r{=}0.33$ / \textbf{0.45} & 81.7 / \textbf{94.2} & 50--59 \\
         & \textbf{0.45} / $r{=}0.55$ & \textbf{89.2} / 79.2 & 60--69 \\
\midrule
Which diff. & other instruction ($\times 4$) & 93.3 & 40--49 \\
            & ground-truth sign & 94.2 & 50--59 \\
            & \cellcolor{oursTint}\textbf{neutral prompt ($\times 4$)} & \cellcolor{oursTint}\textbf{90.8} & \cellcolor{oursTint}40--49 \\
\bottomrule
\end{tabular}}
\end{table}

\subsection{Ablations}
\label{sec:exp:ablation}

\Cref{tab:ablation} varies one design choice at a time on color scenes (\cref{app:dose}).
\textbf{Where:} single-layer residual writes fail even with a ground-truth sign (50.0\% vs.\ 99.2\% for all-layer image K/V), and late-layer values alone fall short of all-layer image K/V (67.5\% vs.\ 94.2\%).
\textbf{When:} writing only on the first call loses most of the gain (59.2\% vs.\ 85.8\%) as closed-loop views pull back to the prior.
\textbf{How much:} unamplified copying stays at 50.0\%, while $r$ forms a peaked window---confirmed on 20 fresh states (240 eps/pt), where $r{=}0.45$ reaches 92.1\% (50.4\% unsteered) and beats all four neighbors (\cref{fig:evidence}).
\textbf{Which difference:} instruction-minus-neutral matches instruction-minus-other within run spread (90.8\% vs.\ 93.3\%).
\textbf{Adaptive usage gating (negative result):} attenuating $r$ via a soft exponential gate on first-step velocity difference ($s_{\max}{=}12$) tied fixed $r{=}0.45$ on standard LIBERO (92.75\% vs.\ 92.60\%, CI crosses zero), trailed on 37 untouched tasks (93.57\% vs.\ 94.22\%), and lowered fresh color picks to 90.0\% (\cref{tab:main,app:cost}) due to overlapping velocity differences across standard LIBERO (0.023--0.075) and referring (0.020--0.050; \cref{fig:v0_overlap}); we thus keep fixed $r{=}0.45$.

\subsection{Other checkpoints, standard-task cost, and compute}
\label{sec:exp:models}

\Cref{fig:qual}(a) visualizes the cross-model boundary directly in image-key space: on a shared relative $\|\Delta K\|$ scale across 40 starts, Type~A models localize their instruction difference sharply onto the candidate mugs (\pizerofive{}: median $0.059$, $2.1\times$ candidate lift; AlphaBrain: $0.027$, $2.1\times$), whereas Type~B models are diffuse (\pizero{}: $0.015$, $0.7\times$; SmolVLA: $0.005$, $0.9\times$) or structurally zero (MolmoAct2: $0.000$).
We next test \oursname{} across every reproducible Type~A checkpoint (\cref{tab:models}; full taxonomy in \cref{app:typeA}).
AlphaBrain~\cite{alphabrain} (same architecture as \pizerofive{}, fine-tuned from PaliGemma; probe 0.99) improves from 50.0\% to 60.0\% ($+10.0$ points, exploratory; random 49.2\%; \cref{tab:models}).
\oursname{} does not help four others: OpenVLA-OFT~\cite{kim2025oft} (probe 0.66; 7.5\% vs.\ 12.5\%, 75.0\% unsteered empty), frozen-VLM \pizero{} (0.75; 44.2\% vs.\ 49.2\% at $r{=}0.10$; \cref{app:pi0frozen}), UD-VLA~\cite{chen2025udvla} (0.56; post-RoPE 37.5\% vs.\ 34.2\%, and Pre-RoPE dev drops 37.5\%$\to$0.0\% across $r{\in}\{0.15, 0.45, 1.00\}$ vs.\ 41.7\% random), and GR00T~N1.7~\cite{gr00tn1_2025} (LeRobot 0.6.1 \texttt{libero\_10}, 89.5\% sanity), which transitions within one model from causal Type~B ($L_0{=}0.50$) to non-monotonic mid-layer Type~A ($L_2{=}0.76$ worst-fold / $0.82$ mean; $L_3{=}0.74$ mean; object $L_3{=}0.70$) yet yields zero $+y$ flips across all eight single-layer $L_4$ dev conditions (960 eps; 32.5\% vs.\ 34.2\% at $r{=}0.45$; \cref{app:typeA}; X-VLA failed baseline reproduction). Image-token encoding is thus necessary but not sufficient.

\begin{table*}[t]
\centering
\caption{\textbf{\oursname{} across cross-model boundary tiers} (color scenes, 120 eps/cell; named / other / nothing, \%). Held-out unless noted; $r$ chosen on dev; $\Delta$: \oursname{} minus unsteered (paired 95\% CI, pp). $^\ast$Fresh inits 70--79 (native): 94.2/0.0/5.8 vs.\ 50.8/49.2/0.0 ($+43.3$\,pp; \cref{tab:main}). $^\dagger$VLM-frozen LIBERO fine-tune; $r{=}0.45$ gives 75.0\% empty. $^{\mathsection}$Dev (inits 50--59), LeRobot 0.6.1 \texttt{libero\_10} ckpt (179/200=89.5\% sanity); probe 0.76 is peak-$L_2$ worst-fold (0.82 mean vs.\ $L_0{=}0.50$); single-layer $L_4$ write-back yields 0 $+y$ flips across $r{\in}\{0.15..0.75\}$ and \texttt{keep\_txt} ($L_2/L_3$ and DiT-internal writes untested; \cref{app:typeA}). $^\ddagger$Post-RoPE held-out; Pre-RoPE dev drops 37.5\%$\to$0.0\% across $r{\in}\{0.15,0.45,1.00\}$ (\cref{app:typeA}).}
\label{tab:models}
\small
\setlength{\tabcolsep}{4.2pt}
\setlength{\aboverulesep}{0pt}\setlength{\belowrulesep}{0pt}\renewcommand{\arraystretch}{1.07}
\resizebox{\linewidth}{!}{%
\begin{tabular}{llcccccc}
\toprule
\rowcolor{bandTint} Checkpoint & Type & Img. probe & $r$ & Unsteered & Random, same size & \oursname{} & $\Delta$ [95\% CI] \\
\midrule
\rowcolor{bandTint} \multicolumn{8}{l}{\emph{Steerable --- Strong Type~A (high image-token readout + coupled action expert)}} \\
\pizerofive{} (LIBERO)$^\ast$ & \textbf{A (strong)} & \textbf{0.91} & 0.45 & 50.0 / 50.0 / 0.0 & 50.0 / 50.0 / 0.0 & \cellcolor{oursTint}\textbf{89.2} / 0.0 / 10.8 & \textcolor{gainGreen}{$\mathbf{+39.2}$} [$+34.2$, $+44.2$] \\
AlphaBrain (LIBERO only) & \textbf{A (strong)} & \textbf{0.99} & 0.55 & 50.0 / 50.0 / 0.0 & 49.2 / 47.5 / 3.3 & \cellcolor{oursTint}\textbf{60.0} / 15.8 / 24.2 & \textcolor{gainGreen}{$\mathbf{+10.0}$} [$+4.2$, $+15.8$] \\
\midrule
\rowcolor{bandTint} \multicolumn{8}{l}{\emph{Uncoupled Type~A --- image signal present, action head uncoupled (necessary, not sufficient)}} \\
\color{mutedText}\pizero{} (LIBERO, VLM frozen)$^\dagger$ & \color{mutedText}A (uncoupled) & \color{mutedText}0.75 & \color{mutedText}0.10 & \color{mutedText}49.2 / 44.2 / 6.7 & \color{mutedText}45.0 / 47.5 / 7.5 & \color{mutedText}44.2 / 46.7 / 9.2 & \color{mutedText}$-5.0$ [$-10.8$, $0.0$] \\
\color{mutedText}GR00T~N1.7 (LIBERO-10, $L_4$)$^{\mathsection}$ & \color{mutedText}A (uncoupled) & \color{mutedText}0.76 & \color{mutedText}0.45 & \color{mutedText}34.2 / 34.2 / 31.7 & \color{mutedText}36.7 / 37.5 / 25.8 & \color{mutedText}32.5 / 33.3 / 34.2 & \color{mutedText}$-1.7$ [$-8.3$, $+5.0$] \\
\midrule
\rowcolor{bandTint} \multicolumn{8}{l}{\emph{Unsteerable --- weak or absent image-token signal (boundary \& Type~B)}} \\
\color{mutedText}OpenVLA-OFT (LIBERO, LoRA) & \color{mutedText}A (weak) & \color{mutedText}0.66 & \color{mutedText}0.17 & \color{mutedText}12.5 / 12.5 / 75.0 & \color{mutedText}17.5 / 11.7 / 70.8 & \color{mutedText}7.5 / 8.3 / 84.2 & \color{mutedText}$-5.0$ [$-11.7$, $+0.8$] \\
\color{mutedText}UD-VLA (LIBERO-Spatial)$^\ddagger$ & \color{mutedText}A (weak) & \color{mutedText}0.56 & \color{mutedText}0.81 & \color{mutedText}34.2 / 39.2 / 26.7 & \color{mutedText}36.7 / 34.2 / 29.2 & \color{mutedText}37.5 / 37.5 / 25.0 & \color{mutedText}$+3.3$ [$-0.8$, $+8.3$] \\
\color{mutedText}\pizero{} / SmolVLA / MolmoAct2 & \color{mutedText}B & \color{mutedText}0.50--0.54 & \color{mutedText}-- & \color{mutedText}-- & \color{mutedText}-- & \multicolumn{2}{c}{\textcolor{mutedText}{\emph{Omitted (no img.\ K/V signal; \cref{tab:family})}}} \\
\bottomrule
\end{tabular}}
\end{table*}

\textbf{Standard-task cost and compute.}
Across the four original LIBERO suites (native engine, 2,000 eps/cond.; \cref{tab:libero4} in \cref{app:cost}), \oursname{} ($r{=}0.45$) lowers average success from 96.65\% (published 96.85\%) to 92.60\% ($-4.05$\,pp; $-2.54$ on 37 untouched tasks, 96.76\%$\to$94.22\%), with modest drops on Spatial/Object/Goal ($-2.20$/$-3.00$/$-2.00$) and $-9.00$ on long-horizon LIBERO-10 (92.40\%$\to$83.40\%).
On LIBERO-Spatial, the neutral prompt alone drops 18.6\,pp (98.0\%$\to$79.4\%), confirming \oursname{} restores most standard instruction following via image K/V.
Adding one prefix pass while keeping one 10-step Euler rollout gives 7.8\,s median color runtime vs.\ 4.6\,s unsteered (9.9\,s for PSG+\oursname{}; \cref{app:cost}).

\subsection{Discussion}
\label{sec:exp:discussion}

\textbf{Why image K/V write-back works.}
In \pizerofive{}'s bidirectional prefix, image tokens already localize the named object in patch coordinates (\cref{fig:qual}(a)), yet their natural difference $\Delta^{K},\Delta^{V}$ is too small to outvote the action expert's spatial or task prior in closed loop. Rescaling the policy's own spatial difference to a fixed RMS ($r{=}0.45$) while locking the neutral text rows amplifies grounded visual evidence directly at the expert's cross-attention interface, which explains why one untuned scale transfers from two-mug color scenes to OOD LIBERO-CF targets without training. Even with perfect visual grounding, however, closed-loop success remains bounded by the frozen action expert's manipulation repertoire (e.g., unlearned LIBERO-CF objects stay at 0\%).

\textbf{Complementarity with output-space guidance.}
Classifier-free guidance~\cite{liberocf} and PSG~\cite{zhang2026psg} intervene inside or after the action expert, requiring extra action-head rollouts (and noun-phrase attention masks in PSG) without strengthening upstream representations. Acting strictly upstream on VLM image K/V leaves the action expert untouched (two prefix passes, one 10-step flow rollout), yielding a $+17.5$-point edge on paired color scenes. Although stacking PSG atop \oursname{} is compatible as an ablation (93.8\% on object scenes, CIs crossing zero; \cref{tab:main}), we avoid jointly editing the action head as our primary fix because coupling task-specific masks and action-space heuristics reduces generality and adds complexity.

\textbf{Trade-off with standard tasks and the Type~A/B boundary.}
Because \oursname{} replaces the text prompt with $l_0$ and routes all instruction information through image K/V, long-horizon multi-step tasks such as LIBERO-10 incur a measurable side effect ($-9.0$ points vs.\ $-2.0$ to $-3.0$ on short-horizon suites; \cref{tab:libero4} in \cref{app:cost}), and overlapping open-loop velocity differences prevent a simple per-step gate from turning writes off selectively (\cref{fig:v0_overlap} in \cref{app:cost}).
Across 14 checkpoints, bidirectional attention and image-token readout are necessary but not sufficient: weak or uncoupled experts (OpenVLA-OFT, frozen-VLM \pizero{}, Pre-RoPE-corrected UD-VLA, and single-layer $L_4$ write-back on GR00T~N1.7) still ignore amplified image K/V (\cref{tab:models}), and even for Type~A models, \oursname{}'s ceiling is bounded by the pretrained VLM's native visual grounding quality. Yet within a strong Type~A backbone, a single untuned scale ($r{=}0.45$) transfers from two-mug color scenes to 40 diverse LIBERO-CF tasks without dataset-specific tuning. Designing future VLAs with an explicit, strongly coupled vision-to-action grounding channel would make training-free test-time steering broadly applicable across architectures.

%% file: sec/conclusion.tex
\section{Conclusion}
\label{sec:conclusion}

A frozen \pizerofive{} encodes the instruction in expert-read image K/V, but too weakly to overcome its training prior. Tracing instructions across 14 checkpoints separates models carrying instruction signals in image K/V (type~A) from those dropping them (type~B). Writing \pizerofive{}'s own instruction-minus-neutral difference back into image K/V at fixed norm ($r{=}0.45$) lifts fresh held-out color accuracy from 50.8\% to 94.2\%, beats tuned action guidance and PSG by 17.5 points on paired states, and doubles three-suite LIBERO-CF success (11.4\%$\to$22.8\%) without training, showing that locating where instructions drop guides both where to steer and when steering holds.

\paragraph{Limitations.}
First, evaluations are in LIBERO simulation, neutral prompts $l_0$ are hand-written or rule-stripped, and $r$ is chosen on dev states and untested on real robots.
Second, gains are upper-bounded by the frozen VLM's pretrained visual grounding and validated mainly on \pizerofive{} (plus exploratory AlphaBrain); released \pizero{} and SmolVLA are type~B, MolmoAct2 succeeds via text, RynnVLA-002~\cite{rynnvla002} is unclassified, and newer \pizerofive{} models are closed. We found no inference-time fix for type-B models (\cref{app:typeB}), and \oursname{} fails on OpenVLA-OFT, frozen-VLM \pizero{}, Pre-RoPE UD-VLA, and single-layer $L_4$ write-back on GR00T~N1.7 (\cref{sec:exp:models}); causal masking (\cref{app:path}) predicts possibility, not presence.
Third, gains concentrate on positional or habitual priors, with a 4.05-point cost on standard LIBERO (largest on LIBERO-10) that soft velocity gating could not remove due to signal overlap (\cref{sec:exp:ablation,app:cost}, \cref{fig:v0_overlap,tab:libero4}).

%% file: sec/appendix.tex
\appendix

\section{The instruction's path to the action}
\label{app:path}
In the VLAs we study, the camera images and the instruction are tokenized into one prefix that a vision-language model processes, and an action head reads the result.
In \pizerofive{} the prefix is processed with bidirectional attention, so image tokens can attend to the text, and the action expert attends at every layer $\ell$ to the prefix keys $K_\ell$ and values $V_\ell$; its first action chunk is then executed and the policy is queried again on the next observation.
The instruction can therefore reach the action only through a fixed sequence of stages: the text tokens, the image tokens, the keys and values that the expert reads, the first action chunk, and the closed loop.

For a feature $h(o, l)$ at any of these stages, we call
\begin{equation}
d_h(o; l, l') = h(o, l) - h(o, l')
\label{eq:stage-diff}
\end{equation}
its instruction difference between two prompts on the same observation.
At each stage we ask whether this difference identifies the named object: whether a linear probe decodes the target from $h(o, l)$ on held-out scenes, whether attention from the instruction moves toward the named object when the instruction changes, and whether the first action and the closed-loop choice move toward it.
The stage at which the difference stops identifying the target is where the instruction is lost.
Two cases matter for a fix that writes the difference back.
If the difference is present up to the keys and values that the expert reads but the closed loop still follows the prior, the signal is there and too weak, and making it larger at that site is a candidate fix.
If it is already absent from the image tokens, there is nothing at that site to make larger.
This second case can be predicted from the architecture alone in one situation: when the images precede the text under a causal attention mask, image tokens cannot attend to the instruction, so their keys and values do not depend on it at all; the converse does not hold, and \cref{sec:diag} measures the stages directly.

\section{Where to write, and relation to guidance and steering}
\label{app:relation}
The diagnosis decides two things, and the exact site is a third that we tuned.
First, the cause: in \pizerofive{} the difference is present but too small, so the method amplifies it rather than replacing it.
Second, whether the method applies: it amplifies a difference that the policy already computes, so it needs a stream that carries one, and \cref{sec:diag} measures, for each model, where on the instruction's path the difference is still present.
The site within such a stream is not given by the diagnosis.
In \pizerofive{} (type A) both the image and the text keys and values carry the difference; with a ground-truth-signed direction (built as in \cref{sec:method}, on the valid text-token rows for the text site), writing the image keys and values moves the closed loop further than writing the text ones (\cref{supp:site}), so we write the image keys and values, at all layers.
This choice was made on development states for one model; we state it as what worked for \pizerofive{}, not as a rule that selects the site for any type-A model.
Writing the residual stream of the image tokens at every layer also moves the policy, but at the same multiple it picks the named object less often and leaves more episodes with nothing picked (\cref{fig:supp-site}); a single middle layer, as in prior activation steering~\cite{panickssery2023caa,stolfo2024instr}, does not move it even with the ground-truth sign, and writing only the late-layer values is not enough (\cref{sec:exp:ablation}).

For type-B models the image tokens carry no target information to amplify.
When images come before text under a causal mask, this holds by construction: the image keys and values do not depend on the instruction at all.
In SmolVLA the prefix is bidirectional, so the image difference is not zero, but a linear probe on image tokens reads the target near chance (0.54--0.59 across scene groups, against 0.91 in \pizerofive{}), so amplifying that difference has little target direction to amplify; we did not run it.
Bidirectional attention is therefore necessary for type A but not sufficient: \pizero{} and two SmolVLA checkpoints attend bidirectionally over the prefix and are still type B.
The only site left is the text stream.
\Cref{app:typeB} shows that the policy's own text difference does not move the first action there, and that a direction which does move it, at the one size we ran in closed loop, breaks the closed loop, so we do not claim the method for type-B models.

\paragraph{Relation to guidance and activation steering.}
\Cref{eq:write} has the extrapolation form of classifier-free guidance, but it acts on the prefix keys and values that the expert reads, whereas guidance in action space~\cite{liberocf} extrapolates the predicted actions of two branches; \cref{sec:exp:main} compares the two on the same states with the guidance scale tuned (our guidance runs on the flow velocity at every denoising step, not on the final chunks).
Adding a prompt-contrast difference to a cached key--value prefix~\cite{belitsky2025kv} or to activations~\cite{stolfo2024instr} is known in language models, where the direction is computed once, from a set of prompts, and reused; the activation work also rescales it per input. Here the difference itself is recomputed from the current observation at every call and written only into image rows, and its size, not its multiplier, is fixed. Writing at every call and fixing the size both matter (\cref{sec:exp:ablation}; Supp.~\ref{supp:dose}).
The closest edit on a robot policy~\cite[App.~G]{grant2026notall} is also training-free and also on \pizerofive{}: it replaces the instruction with a filler string and adds, in one residual layer and only on the instruction tokens, a direction averaged from rollouts under the true instruction, which restores a goal the policy already executes when no instruction is given; its stated scope does not test overriding a competing prior. Our setting is the one it leaves out: the instruction is present and the closed loop is pulled back by the prior. We write into the image keys and values of every layer, with a difference recomputed from the current observation at every call, and we have not run their edit in our setting.

Concurrent PSG~\cite{zhang2026psg} is also training-free on \pizerofive{} and reaches a similar diagnosis by attention masking: the image tokens attend to the object nouns, but a direct path from the instruction to the actions overrides them.
It guides the output velocity, adding the change caused by blocking the main-camera image tokens from the noun tokens and removing the change caused by blocking the actions from the instruction; it needs no second prompt, but three expert passes per integration step.
We instead write a difference between two prompts into the image keys and values and leave the action expert's passes unchanged.
PSG is evaluated where an object moves or the task changes, not on objects that differ only in an attribute, and its weights were chosen on start states that are also in its evaluation set.
On LIBERO-CF Spatial both methods report similar success without training (PSG 24.7\% to 30.9\%, ours 23.1\% to 30.4\%), but from different runs and with different guidance baselines, so we do not rank them.
On our scenes we ran PSG with its default weights ($a{=}5$, $b{=}1$) and with $a{=}10$, $b{=}1$ chosen on our development states, in one run with the write-back on the same test states and noise. On the color scenes PSG picks the named mug in 70.8\% and 74.2\% of episodes against 91.7\% for ours (differences $+20.8$ and $+17.5$ points, 98.75\% intervals $[+10.8, +30.8]$ and $[+5.0, +29.2]$). On the object scenes it reaches 85.0\% and 81.3\% against 78.8\% for ours in this run, and neither difference is significant.

Concurrent DeRail~\cite{hong2026derail} is also training-free and includes \pizerofive{}, but addresses a different problem: the instruction is switched mid-execution and the policy is pulled toward the demonstrated trajectories of other tasks.
It extrapolates the output action chunk away from the actions predicted under those tasks' instructions, selected and weighted by the end-effector's distance to their demonstrations, so it needs a demonstration library and one extra policy pass per competing task.
Like action guidance it acts on the output actions; we write into the image keys and values and need neither demonstrations nor a prompt naming the other object.

\paragraph{Choices we have not compared.}
We have not tested other wordings of $l_0$.
Running the policy on $l$ and adding $(s_t-1)\Delta_\ell$ gives the same image keys and values but keeps the instruction in the text ones; we have not compared the two.
We have also not compared recomputing the difference with reusing the first call's difference, nor writing image rows only with writing all rows.

\section{Protocol of the two-object experiments}
\label{app:cfg}
\paragraph{Setup.}
We use the six color scenes and four object scenes of \cref{sec:diag}, two instructions per scene (one per object), and ten initial states per scene that were not used to develop the method or choose its magnitude.
This gives 120 episodes per condition for color and 80 for objects.
We compare against four controls that use at most the neutral prompt:
the unsteered policy with the original instruction;
the policy on the neutral prompt alone (the recipient of our write-back, with nothing written);
two prompt rewrites that make the color more salient (repeating it, and capitalizing it);
and a random direction written at the same magnitude as ours.
We also run classifier-free guidance on the flow velocity of the action expert, $v = v_l + w\,(v_l - v_{\text{neg}})$ at each of the ten denoising steps with a shared $x_t$; this is the guidance of~\cite{liberocf} with $\omega = 1 + w$, except that they extrapolate the final action chunks of two separate denoising runs (their $\pi_{0.5}$ setting $\omega = 1.5$ corresponds to $w = 0.5$). We use an empty prompt as the negative branch, as they do, and the other instruction, which needs the other object's full description; for each negative we choose $w\in\{0.5, 1.5, 3\}$ on the development states by the mean of color and object success, ties to the smaller $w$ ($w{=}3$ for the other instruction, $w{=}1.5$ for the empty prompt). The comparison and its decision rule were registered before the test run; $w{=}0.5$ was added after the results for $w\in\{1.5,3\}$ had been seen, and it did not change the selected values.
We also run their form, in a later registered run: the instruction and the negative branch each run the full ten denoising steps from the same noise, and the final chunks are extrapolated, $a = a_l + w\,(a_l - a_{\text{neg}})$, with the same grid and selection rule ($w{=}0.5$ is selected for both negatives).
As a reference that uses privileged information, we also write a direction signed by the ground-truth target.

\paragraph{What is tuned.}
The method trains no parameters, but it is not free of choices made with labels.
The scale $r$, the absolute form of $s_t$, the write site, and writing at every call were all chosen by closed-loop success, which needs the target label, on development initial states (20 per scene); the comparison in \cref{sec:exp:main} uses 10 other initial states of the same scenes, and we fixed $r=0.45$ before running it.
The scenes themselves are not held out; LIBERO-CF (\cref{sec:exp:liberocf}) applies the same $r$ to scenes and tasks never used for any choice.

\section{Two-object results in detail}
\label{app:main}
\paragraph{Controls and paired baselines (inits 60--69).}
On the earlier paired held-out states (inits 60--69), instruction write-back makes the frozen policy pick the named mug in 89.2\% of color episodes, while every control that changes the same internals without the instruction stays at 50.0\% (\cref{tab:main}).
The unsteered policy reaches 50.0\% because it always takes the mug on the same side.
The neutral prompt, both rewrites, and the random direction stay at exactly that rate.
None of our failures is a wrong pick: in the other 13 of 120 episodes the policy picks up nothing (\cref{app:failure}).
The ground-truth-signed direction, run on the development states, reaches 94.2\% there, as does our write-back.
The random direction changes the choice in no episode: its first-chunk shift toward the named mug is $+0.02$, against $+1.10$ for ours, so at this size a direction that does not carry the instruction leaves the policy where it was.
Action-space guidance moves the choice less.
In a separate run on the same test states and noise, with $w$ tuned on the development states, it reaches 74.2\% with the other instruction as the negative and 60.0\% with the empty one, against 91.7\% for ours in that run; ours is higher by $+17.5$ points (98.75\% CI $[+7.5, +27.5]$) and $+31.7$ points ($[+22.5, +40.0]$).
Guidance gains only on the side the prior works against: it picks the named mug on that side in 29 and 12 of 60 episodes, against 54 for ours, and on the other side all three pick it in at least 56 of 60.
At their own setting ($w{=}0.5$) guidance stays at the unsteered level on color scenes (52.5\% and 51.7\%), and ours is higher by $+39.2$ and $+40.0$ points (98.75\% CI $[+31.7, +45.8]$ and $[+32.5, +46.7]$).
Their final-chunk form gives the same color outcome as the velocity form at $w{=}0.5$ in every test episode (52.5\% and 51.7\%; ours higher by the same margins), and 80.0\% and 86.3\% on object scenes, where ours does not differ from it ($+1.3$, 98.75\% CI $[-10.0, +12.5]$; $-5.0$, $[-13.8, +3.8]$). At larger $w$ the final-chunk form leaves more object episodes with nothing picked (26.3\% named at $w{=}3$ with the other instruction, against 70.0\% for the velocity form), so the strongest guidance on color remains the velocity form at 74.2\%.
On object scenes, where the unsteered policy is already right in 83.8\% of episodes, the write-back neither helps nor hurts (83.8\%; 11 wrong picks and 2 empty episodes, against 12 and 1).
The method does not fix the 13 remaining failures here, which are not a side preference.
The neutral prompt alone and the random direction fall to 50.0\%, so on these scenes the written signal carries all of the instruction that the unsteered policy uses.
On object scenes ours and guidance do not differ: $+11.3$ points against the other-instruction negative (98.75\% CI $[-1.3, +25.0]$) and $-3.8$ against the empty one ($[-15.0, +7.5]$).
At $w{=}0.5$ they do not differ either: $-5.0$ ($[-13.8, +3.8]$) and $0.0$ ($[-8.8, +8.8]$).
Increasing the magnitude from $r{=}0.45$ to $0.55$ lowers color success to 79.2\%, again by picking nothing rather than picking wrong.
Full named / other / nothing splits (\%) for the compact rows in \cref{tab:main} (inits 60--69):
unsteered / neutral / random on object scenes are 83.8 / 15.0 / 1.3, 50.0 / 50.0 / 0.0, and 50.0 / 50.0 / 0.0;
action guidance empty ($w{=}1.5$) is 60.0 / 32.5 / 7.5 (color) and 85.0 / 6.3 / 8.8 (object), and other-instruction ($w{=}3$) is 74.2 / 19.2 / 6.7 and 70.0 / 0.0 / 30.0;
final-chunk guidance ($w{=}0.5$) empty is 51.7 / 47.5 / 0.8 and 86.3 / 11.3 / 2.5, and other-instruction is 52.5 / 47.5 / 0.0 and 80.0 / 11.3 / 8.8;
PSG default ($a{=}5, b{=}1$) is 70.8 / 23.3 / 5.8 and 85.0 / 10.0 / 5.0, and dev-tuned ($a{=}10, b{=}1$) is 74.2 / 20.0 / 5.8 and 81.3 / 3.8 / 15.0.

\paragraph{Fresh held-out states (official native engine, inits 70--79).}
To verify the method directly inside the official native \texttt{PaliGemma.llm} forward pass (eliminating the 0.77\% bf16 Frobenius discrepancy between a hand-unrolled layer loop and the native engine) on never-seen initial states, we evaluate 200 paired episodes per condition on inits 70--79 (120 color, 80 object).
On color scenes, unsteered \pizerofive{} achieves 50.8\% (61/120, 59 wrong, 0 empty), whereas \oursname{} ($r{=}0.45$) reaches 94.2\% (113/120, 0 wrong, 7 empty; paired $+43.3$ points, 95\% CI $[+39.2, +47.5]$, Bonferroni 98.33\% CI $[+37.5, +48.3]$).
On object scenes, unsteered achieves 85.0\% (68/80) and \oursname{} 86.3\% (69/80; $+1.3$ $[-6.3, +8.8]$), giving 91.0\% (182/200) overall.
The soft usage-gated variant reaches 90.0\% on color (108/120, 1 wrong, 11 empty; $-4.2$ $[-10.8, +2.5]$ vs.\ fixed $r{=}0.45$, with 4 of the 5 lost episodes in a single high-scale scene) and 90.0\% on object (72/80; $+3.8$ $[0.0, +8.8]$ vs.\ fixed $r{=}0.45$, lower bound touching zero).
A clean multi-factor joint variant combining PSG with \oursname{} (native engine, corrected negative branch, tuned weights; not attributable to a single factor against earlier exploratory joint runs) reaches 90.0\% on color (108/120, 12 empty) and 93.8\% on object (75/80, 1 wrong, 4 empty), or 91.5\% overall (183/200; $+0.5$ $[-4.5, +5.5]$ vs.\ \oursname{} alone).

\section{LIBERO-CF in detail}
\label{app:liberocf}
\paragraph{Setup.}
LIBERO-CF~\cite{liberocf} re-uses LIBERO scenes but asks for a task other than the one the scene was trained with, so the prior to overcome is the original task rather than a side.
We evaluate three suites with the official protocol and the exact same $r{=}0.45$ without tuning: CF-Spatial (15 tasks, 750 episodes/condition), CF-Object (10 tasks, 500 episodes/condition), and CF-OOD (15 tasks, 750 episodes/condition; note: these are reported per suite and as their three-suite unweighted mean matching~\cite{zhang2026psg}, rather than the four-suite average including CF-Long reported in~\cite{ji2026lds}, where the baseline labeled ``SAM'' refers to Sharpness-Aware Minimization~\cite{zhang2026flatness}).
The neutral prompt for each task is written before running (\cref{supp:neutral}).
Published baselines from~\cite{liberocf} and~\cite{zhang2026psg} are copied for unpaired reference only (PSG~\cite{zhang2026psg} reports first-close Reach rather than LIBERO-CF Grounding: Spatial 30.3 $\to$ 38.8\%, Object 7.4 $\to$ 28.4\%, OOD 15.5 $\to$ 25.5\%).

\paragraph{Results.}
Without training, \oursname{} raises instructed-object success and grounding on all three suites (\cref{tab:liberocf}):
on CF-Spatial, success rises from 23.1\% to 30.4\% ($+7.3$ points, task-level paired 95\% CI $[+1.6, +14.0]$) and grounding from 38.5\% to 45.1\% ($+6.5$ $[+1.3, +12.3]$), while original-task success drops from 59.3\% to 51.3\% ($-8.0$ $[-16.0, -0.8]$; grounding 63.1\% $\to$ 58.0\%);
on CF-Object, success rises from 4.8\% to 16.0\% (24/500 $\to$ 80/500, paired $+11.2$ $[+9.0, +13.8]$) and grounding from 10.8\% to 27.6\% ($+16.8$ $[+13.6, +20.0]$);
on CF-OOD, success rises from 6.3\% to 22.1\% (47/750 $\to$ 166/750, paired $+15.9$ $[+13.1, +18.7]$) and grounding from 20.5\% to 43.9\% ($+23.3$ $[+19.9, +26.8]$).
Because the public LIBERO-CF evaluation script does not define the original-task (B.) metric for CF-Object or CF-OOD, we infer B.\ from the scene's original LIBERO target (unsteered B.\ success 67.0\% on Object and 70.5\% on OOD, closely matching the 66.8\% and 69.6\% reported in~\cite{liberocf}); under this definition, \oursname{} lowers original-task success to 50.6\% (Object) and 39.1\% (OOD), and original-task grounding from 70.2\% to 56.6\% (Object) and 73.7\% to 45.6\% (OOD).
On CF-Spatial, success rises both on same-category bowl swaps ($+4.8$ $[+0.4, +9.2]$) and category swaps ($+8.6$ $[+5.2, +12.0]$), with all category-swap gains on the five cookie-box tasks and zero contact on the five ramekin tasks (0/250 each); similarly on CF-Object, gains concentrate on alphabet soup ($+62$ points), cream cheese ($+26$), and salad dressing ($+14$), while butter, tomato sauce, milk, bbq sauce, and chocolate pudding remain at 0/50 for both conditions.
On CF-Spatial, the random-direction control runs on the neutral prompt and lowers instructed grounding by 27.9 points (success 3.5\%, grounding 10.7\%, original-task success 80.5\%), largely because removing the referring phrase on the five bowl tasks restores the training instruction itself.

\section{Ablations in detail and the write-size window}
\label{app:dose}
\begin{figure}[t]
\centering
\includegraphics{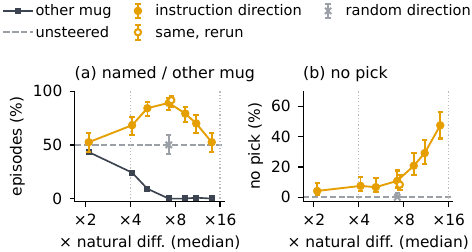}%
\caption{\textbf{A fixed write size has a window.} (a) Episodes picking the named mug (circles) and the other mug (squares) and (b) episodes with nothing picked, against the write size $r$ (\cref{fig:method}; $r{=}0.15$ to $0.80$ from left), given as the median multiple of the natural difference to a neutral prompt over inference calls; color scenes, 120 episodes per point with Wilson 95\% intervals, held-out initial states (60--69) of \cref{tab:main}. Hollow circle: $r{=}0.45$ run a second time (drawn slightly to the right); cross: a random direction of the same size; dashed: unsteered; dotted verticals: $\times$4 and $\times$16 of \cref{fig:supp-site}, whose natural difference is to the other instruction, so the two axes are not the same quantity.}
\label{fig:dose}
\end{figure}

Each ablation changes one choice of \cref{sec:method} on the color scenes and asks whether that choice is needed (\cref{tab:ablation} in \cref{sec:exp:ablation}).
\textbf{Where to write.}
With the same ground-truth-signed direction at 16 times its unit size, on the same initial states, writing the residual stream at layer 10 (one layer) changes no choice (50.0\%), writing all layers' image keys and values picks the named mug in 99.2\% of episodes, and a random direction of that size in the image keys and values changes none (50.0\%).
Writing only the values of the late layers gives 67.5\%, and 75.8\% at twice the magnitude.
\textbf{When to write.}
Writing only at the first inference call almost never leaves the policy frozen (1 of 120 episodes picks nothing, vs.\ 16) but loses most of the gain (59.2\% vs.\ 85.8\% when writing at every call, in a separate run on the same initial states as \cref{tab:main}, where the same setting gives 89.2\%); after the first call the policy returns to its usual side in most episodes whose named object is on the other side (\cref{app:failure}).
\textbf{How much.}
Copying the other instruction's keys and values unchanged leaves the choice at 50.0\%; amplifying the difference flips it.
Success rises with $r$ up to $0.33$--$0.45$ and falls beyond (\cref{fig:dose}): below the window the policy keeps its usual side (52 of 120 pick the other mug at $r{=}0.15$), above it the policy freezes (57 of 120 pick nothing at $r{=}0.80$) and never picks the other mug; the random direction at the same size never freezes, so the freezing comes from size along the instruction direction, not size alone.
On 20 further initial states that no other run used (240 episodes per point; $r\in\{0.25,0.33,0.45,0.55,0.65\}$, registered before running), the window holds (\cref{fig:evidence}): $r{=}0.45$ succeeds in 92.1\% against 50.4\% unsteered, and each of the other four sizes is lower than $0.45$ (paired differences $-10.8$ to $-25.4$ points, Bonferroni-corrected 98.75\% intervals all below zero), again with the other mug below the window and nothing above it.

\textbf{Which difference.}
On the same states, amplifying the instruction-minus-neutral difference gives 90.8\% and the difference to the other instruction 93.3\%, a gap smaller than the spread across four runs of the same setting on the same states (85.8\% to 91.7\%; \cref{supp:stats}), so dropping the second instruction costs little; the ground-truth-signed direction, on other states, reaches 94.2\%.

\section{Cost and Standard-Task Side Effects}
\label{app:cost}
\paragraph{Standard LIBERO suites (6,000-episode native evaluation).}
Because \oursname{} executes the policy on a neutral prompt and injects the instruction exclusively through the image keys and values, we evaluate its side effect across all four standard LIBERO suites in the official native engine (40 tasks $\times$ 50 trials $= 2{,}000$ paired episodes per condition; \cref{tab:libero4}).
Our unsteered \pizerofive{} baseline reproduces the published average within 0.20 points (96.65\% vs.\ 96.85\%; LIBERO-10 exactly matches 92.40\%).
Fixed \oursname{} ($r{=}0.45$) lowers four-suite average success by 4.05 points to 92.60\% (95\% CI $[-5.25, -2.85]$), with modest drops on Spatial ($-2.20$), Object ($-3.00$), and Goal ($-2.00$) and the largest drop on long-horizon LIBERO-10 ($-9.00$ points, 92.40\% $\to$ 83.40\%).
Restricting to the 37 tasks never inspected during earlier exploratory debugging yields 96.76\% $\to$ 94.22\% ($-2.54$ points, $[-3.68, -1.41]$).
Earlier on LIBERO-Spatial alone, running the neutral prompt with no write-back already dropped success from 98.0\% to 79.4\% ($-18.6$ points), confirming that \oursname{} restores most, though not all, standard instruction following through the written image keys and values.

\begin{table}[t]
\centering
\caption{\textbf{Side effect on the four original LIBERO suites (\pizerofive{}, native engine, 50 trials/task, 6,000 eps).} Success rate (\%) and paired difference vs.\ Unsteered (points, 95\% CI). Clean 37 tasks excludes 3 tasks inspected during early debugging.}
\label{tab:libero4}
\scriptsize
\setlength{\tabcolsep}{3pt}
\setlength{\aboverulesep}{0pt}\setlength{\belowrulesep}{0pt}\renewcommand{\arraystretch}{1.14}
\resizebox{\linewidth}{!}{%
\begin{tabular}{lcccc}
\toprule
\rowcolor{bandTint} Suite & Unsteered & \oursname{} & Soft-Gated & $\Delta$ (\oursname{}) \\
\midrule
LIBERO-Spatial & 98.00 & \cellcolor{oursTint}95.80 & 95.60 & $-2.20$ [$-4.20$, $-0.20$] \\
LIBERO-Object & 98.60 & \cellcolor{oursTint}95.60 & 96.60 & $-3.00$ [$-5.00$, $-1.00$] \\
LIBERO-Goal & 97.60 & \cellcolor{oursTint}95.60 & 93.60 & $-2.00$ [$-4.00$, $+0.00$] \\
LIBERO-10 & 92.40 & \cellcolor{oursTint}83.40 & 85.20 & $-9.00$ [$-12.40$, $-5.80$] \\
\midrule
\rowcolor{bandTint} \textbf{All 40 tasks} & \textbf{96.65} & \cellcolor{oursTint}\textbf{92.60} & 92.75 & $-4.05$ [$-5.25$, $-2.85$] \\
Clean 37 tasks & 96.76 & \cellcolor{oursTint}94.22 & 93.57 & $-2.54$ [$-3.68$, $-1.41$] \\
\bottomrule
\end{tabular}}
\end{table}

\begin{figure}[t]
\centering
\includegraphics[width=\linewidth]{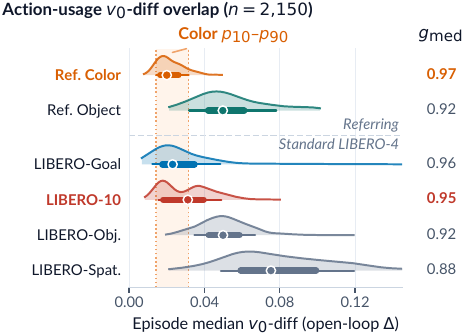}
\caption{\textbf{Open-loop velocity-difference distributions overlap across referring and standard LIBERO suites, preventing selective gating.}
Episode-median first-step $v_0$-diff between $l$ and $l_0$ ($n{=}2{,}150$ native episodes, excluding 50 LIBERO-Goal episodes where $l_0{=}l$; half-violin, $p_{10}$--$p_{90}$ whisker, IQR bar, median dot). The referring-color $p_{10}$--$p_{90}$ band (shaded) overlaps LIBERO-Goal and LIBERO-10, so soft gating $g{=}\exp(-v_0/0.60)$ keeps $g_{\text{med}}$ high ($0.88$--$0.96$ vs.\ $0.97/0.92$).}
\label{fig:v0_overlap}
\end{figure}

\paragraph{Why soft usage gating failed to reduce the cost.}
We tested attenuating $r$ per call by $g_t = \max(0.15, \exp(-v_{0,t}/\tau))$ with $\tau{=}0.60$ (locked on referring dev states) and a scale cap $s_{\max}{=}12.0$, where $v_{0,t}$ is the RMS difference in unsteered first-step action velocity between $l$ and $l_0$.
Across all 6,000 episodes, $s_{\max}{=}12.0$ never triggered ($s_{k,\max} \le 11.85$), and the true $v_{0,t}$ distributions on standard LIBERO (suite medians 0.023--0.075, with Goal 0.023 and LIBERO-10 0.031) heavily overlapped referring scenes (color median 0.020, object median 0.050; \cref{fig:v0_overlap}).
Consequently, $\tau{=}0.60$ barely attenuated standard tasks (median gate $0.882$--$0.962$, effective $r_{\text{eff}} = 0.397$--$0.433$), tying fixed $r{=}0.45$ overall (92.75\% vs.\ 92.60\%, $+0.15$ $[-1.20, +1.50]$), scoring slightly lower on the 37 untouched clean tasks (93.57\% vs.\ 94.22\%, $-0.65$ $[-1.95, +0.65]$), and dropping fresh referring color accuracy from 94.2\% to 90.0\%. (On the 3 tasks inspected in an earlier buggy run, the gated variant recovered $+10.0$ points overall and $+12.0$ points on unseen trials 25--49, primarily on LIBERO-10 task 2, but this was offset by losses on untouched clean tasks such as Spatial task 7 and Goal tasks 2 and 9.)
Note that LIBERO-Goal task 7 (\emph{``turn on the stove''}) has $l_0 = l$ so all three conditions execute unsteered (50/49/50 successes due to environment RNG advancement across alternating resets in one instance, $<0.05$ points impact overall).

\paragraph{Episode-median write multipliers ($s_t$).}
In the official native engine at $r{=}0.45$, episode-median $s_t$ (\texttt{s\_k\_med}) has median $6.7\times$ ($6.71$, IQR $5.30$--$8.22$, range $4.19$--$11.26$; $n{=}120$) on fresh color scenes, $2.6\times$ ($2.57$, IQR $2.41$--$2.85$, range $1.94$--$3.61$; $n{=}80$) on fresh object scenes, and $2.8\times$ ($2.78$; $n{=}1{,}950$ steered episodes excluding the 50 LIBERO-Goal task-7 $l_0{=}l$ episodes; by suite: Spatial $2.47$, Object $2.45$, Goal $3.50$, LIBERO-10 $3.20$) on the four standard LIBERO suites.
For comparison, \cref{tab:supp-s} in \cref{supp:dose} reports per-call medians pooled across all inference calls on earlier held-out states 60--69 ($7.2\times$ color, $2.6\times$ object), which weights longer episodes more heavily; in \cref{fig:supp-site}, \oursname{}'s triangle is plotted at $\approx\times 4.2$ in competing-instruction difference units ($0.45 / 0.108$, vs.\ neutral-prompt difference $0.082$).

\paragraph{Compute.}
Each inference call runs one additional prefix pass while keeping the action expert at a single 10-step Euler pass.
In the official native engine on fresh color scenes (inits 70--79), median episode runtime is 4.6\,s unsteered, 7.8\,s for \oursname{}, and 9.9\,s for PSG+\oursname{} (which adds extra action-expert passes).
In the earlier paired guidance run (inits 60--69), median color episode runtime was 3.8\,s unsteered, 6.3\,s for \oursname{}, and 6.1--8.2\,s for action-space guidance.

\section{Failures and the prior}
\label{app:failure}
\paragraph{Failures are empty episodes, not wrong picks.}
On the held-out color states (inits 60--69), the 13 failures of the controls run in \cref{tab:main} are all episodes in which the policy picks up neither mug: 5 with the named mug on the side the policy prefers and 8 with it on the other side (on the fresh held-out states 70--79, all 7 failures are likewise empty episodes with 0 wrong picks).
They concentrate in one scene (5 of 20 episodes in one white--red scene, at most 3 in the others) and grow with the write size (25 of 120 at $r{=}0.55$), while the random direction of the same size never leaves an episode empty; the policy stops when it is pushed too hard along the instruction direction, not when it is pushed too hard in general.
Episodes with the write-back are also longer (median 76 steps against 59 unsteered).

\paragraph{Why write at every call.}
The prior acts at every step of the closed loop, not only at the start.
When the write is applied only at the first call, the policy picks the named mug in 59 of 60 episodes whose target lies on its preferred side, but in only 12 of 60 whose target lies on the other side, against 49 of 60 when the write is repeated at every call.
The prior is a preference between the two candidates and not a limit on where the arm can go: with a single mug on the non-preferred side, the unsteered policy picks it up in 87\% of episodes (\cref{sec:method}).

\section{Where type A appears}
\label{app:typeA}

\paragraph{Where type A comes from.}
Across the checkpoints we measured (\cref{tab:typeA}), image keys and values that carry the instruction appear when (a)~the attention mask lets image tokens see the text and (b)~training makes the image tokens depend on the instruction; (c)~later fine-tuning can remove this dependence again.
Condition (a) alone is not enough: PaliGemma~\cite{beyer2024paligemma}, \pizero{}'s and \pizerofive{}'s backbone, has the same bidirectional prefix, yet before robot pretraining its image tokens read the named mug at 0.60.
In \pizero{} and \pizerofive{}, robot pretraining provides (b): it raises the readout to 0.75 and 0.98, but after LIBERO fine-tuning \pizero{} falls back to 0.55 while \pizerofive{} keeps 0.92.
LIBERO fine-tuning alone can also provide it: AlphaBrain's checkpoint~\cite{alphabrain}, with \pizerofive{}'s architecture but fine-tuned on LIBERO directly from PaliGemma, reads 0.99 (below).
In OpenVLA-OFT~\cite{kim2025oft}, image tokens see the text only because its LIBERO fine-tuning (with LoRA) replaces the causal mask of the pretrained backbone with bidirectional attention, and they read 0.66, a weak type A.
X-VLA~\cite{zheng2025xvla}, whose bidirectional encoder is pretrained on robot data, reads 0.96; we did not run write-back on it because our evaluation did not reproduce its published LIBERO-Spatial baseline (90.8\% vs.\ 98.2\%, or 91.4\% with official proprioception).
UD-VLA~\cite{chen2025udvla}, which places text before discrete image tokens under a blockwise-causal mask, reads 0.56 (weak type~A).
Structure alone does not give (b) either.
In RynnVLA-002~\cite{rynnvla002} the text precedes the images under a causal mask, so image tokens can attend to it, yet they read 0.54.
In SmolVLA the mask also lets image tokens see the text, but its VLM was trained causally and stays frozen during robot pretraining; its image tokens read 0.54 in the checkpoint with a frozen VLM and 0.51 in the one whose VLM is fine-tuned on LIBERO.
MolmoAct2 fails (a): its images precede the text under a causal mask, and its image keys and values are identical for the two instructions.
These checkpoints differ in more than one ingredient, including co-training on web data, gradient insulation of the backbone and the fine-tuning recipe, and they cannot separate them, so we report this as an observation, not a cause.

\begin{table*}[t]
\centering
\caption{\textbf{Where type A appears} (14 VLA checkpoints across nine families plus the PaliGemma backbone). (a) image tokens can attend to text; (b) training makes them depend on the instruction; (c) later fine-tuning keeps this dependence, which it can also remove. Numbers are the image-token probe of \cref{tab:family} (color scenes), from a separate extraction over all checkpoints, so the two LIBERO rows shared with \cref{tab:family} differ by 0.01; ``code'': read from the released model code or configuration; --: does not apply or not measured. $^*$Bidirectional only after LIBERO fine-tuning. $^\dagger$We did not reproduce its reported LIBERO-Spatial success (90.8\% vs.\ 98.2\%, 91.4\% with official proprioception), so write-back was not run. $^\ddagger$Neither the text tokens nor the image tokens read the instruction, and object pairs are not read either; the probe is not validated on this checkpoint. $^{\diamond}$Text precedes image tokens under blockwise-causal attention. $^{\parallel}$Causal VLM output ($L_0{=}0.50$) followed by 4 bidirectional \texttt{vl\_self\_attention} layers peaking at $L_2$ ($0.76$ worst-fold / $0.82$ mean); single-layer $L_4$ write-back yields 0 $+y$ flips on dev. $^\S$The write-back does not raise its named-object rate (\cref{tab:models}).}
\label{tab:typeA}
\small
\setlength{\tabcolsep}{6pt}
\begin{tabular}{llcccc}
\toprule
Model & Checkpoint & (a) & (b) & (c) & Type \\
\midrule
PaliGemma & no robot data & \cmark{} (code) & \xmark{} 0.60 & -- & B \\
\pizero{} & base & \cmark{} (code) & \cmark{} 0.75 & -- & A \\
\pizero{} & LIBERO & \cmark{} (code) & \cmark{} & \xmark{} 0.55 & B \\
\pizero{} & LIBERO, VLM frozen (ours) & \cmark{} (code) & \cmark{} & \cmark{} 0.75 & A$^\S$ \\
\pizerofive{} & base & \cmark{} (code) & \cmark{} 0.98 & -- & A \\
\pizerofive{} & LIBERO & \cmark{} (code) & \cmark{} & \cmark{} 0.92 & A \\
AlphaBrain & LIBERO only & \cmark{} (code) & \cmark{} 0.99 & -- & A \\
GR00T~N1.7 & LIBERO-10 (LeRobot) & \cmark{} (code)$^{\parallel}$ & \cmark{} 0.76 & -- & A$^{\S}$ \\
OpenVLA-OFT & LIBERO, LoRA & \cmark{} (code)$^*$ & \cmark{} 0.66 & -- & A (weak)$^\S$ \\
UD-VLA & LIBERO-Spatial & \cmark{} (code)$^{\diamond}$ & \cmark{} 0.56 & -- & A (weak)$^\S$ \\
X-VLA & LIBERO & \cmark{} (code) & \cmark{} 0.96 & -- & A$^\dagger$ \\
RynnVLA-002 & LIBERO & \cmark{} (code) & \xmark{} 0.54 & -- & unclassified$^\ddagger$ \\
SmolVLA & LIBERO, VLM frozen & \cmark{} (code) & \xmark{} 0.54 & -- & B \\
SmolVLA & LIBERO, VLM tuned & \cmark{} (code) & \xmark{} 0.51 & -- & B \\
MolmoAct2 & LIBERO & \xmark{} 0.50 & -- & -- & B \\
\bottomrule
\end{tabular}
\end{table*}

\paragraph{A checkpoint without robot pretraining.}
AlphaBrain's PaliGemma-\pizerofive{} checkpoint~\cite{alphabrain} has the same architecture as \pizerofive{} (PaliGemma with a flow-matching action expert) but different training: it is fine-tuned on LIBERO directly from PaliGemma, with no robot pretraining.
Because we then took robot pretraining to be the source of (b), we predicted type B before probing it; the prediction was wrong.
Its image tokens read the named mug at 0.99, so it is type A.
It reaches 97.8\% on LIBERO-Spatial (100\% reported).
With the size of the write chosen on development initial states ($r{=}0.55$) and evaluated on initial states not used for the choice, the same write-back raises the named-object rate over color and object scenes together from 62.5\% to 68.5\% (paired difference $+6.0$ points, 95\% CI $[+1.0, +11.0]$; on color scenes alone 50.0\% to 60.0\%, \cref{tab:models}; exploratory).

\paragraph{\pizero{} with a frozen VLM.}
\label{app:pi0frozen}
To test whether keeping the image-side signal is enough, we fine-tune \pizero{} base on LIBERO with the released \pizero{} LIBERO recipe, except that the VLM (image encoder and language model) is frozen; only the action expert and its projections train (30k steps, batch 32). Its image keys and values are therefore those of \pizero{} base (probe 0.75, type A). It reaches 85.8\% on LIBERO-Spatial, against 98.8\% for the released checkpoint run with the same code. Unsteered, it picks the mug on its preferred side, as the released checkpoint does. The size of the write was chosen on development initial states among $r \in \{0.10, 0.17, 0.31\}$ (named mug 50, 48 and 20 of 120); $r{=}0.45$ leaves 90 of 120 development episodes with nothing picked. On held-out initial states, $r{=}0.10$ does not change the choice (\cref{tab:models}; paired difference to unsteered $-5.0$ points, 95\% CI $[-10.8, +0.0]$; exploratory). The action expert does not follow the signal its VLM still carries.

\paragraph{UD-VLA Pre-RoPE verification (cross-family boundary).}
In the initial UD-VLA~\cite{chen2025udvla} run (\cref{tab:models}), injecting post-RoPE key differences created a $19\times$--$36\times$ key-to-value norm artifact from token-length positional shifts.
To rule out this confound, we implemented dynamic Pre-RoPE injection across layers 1--31 (72 denoising steps) on clean development states (inits 50--59, 120 color episodes/condition, \texttt{UD-VLA\_LIBERO\_SPATIAL}).
Pre-RoPE injection eliminated the ratio distortion ($k/v$ median $0.79$--$0.82$), revealing a very weak natural image key difference ($m_k$ median $0.017$--$0.020$, bimodal by color-phrase length: $0.013$--$0.020$ for single-word vs.\ $0.031$--$0.048$ for three-word phrases; $4$--$5\times$ weaker than \pizerofive{}).
Scanning $r \in \{0.15, 0.45, 1.00\}$ (requiring $s_k \approx 9\times, 25.5\times, 50.6\times$) monotonically degraded accuracy and increased empty episodes: unsteered 37.5\% (32 empty, 0/88 picks on $+y$) $\to$ $r{=}0.15$: 32.5\% (43 empty, $-5.0$ $[-10.0, 0.0]$) $\to$ $r{=}0.45$: 29.2\% (60 empty, 1/60 $+y$ hit, $-8.3$ $[-15.0, -1.7]$) $\to$ $r{=}1.00$: 0.0\% (119/120 empty), whereas a same-size isotropic random write at $r{=}0.45$ reached 41.7\% (25 empty; $+12.5$ $[+6.7, +18.3]$ above structured write-back, with only 4/120 vs.\ 27/120 out-of-range first actions $|a_0|>2$).
High-multiplier structured amplification thus disrupts discrete FAST action-token decoding rather than overriding the positional prior, confirming a cross-family boundary without advancing to held-out testing.

\paragraph{GR00T~N1.7 within-model Type~B$\to$A transition and single-layer $L_4$ boundary.}
NVIDIA GR00T~N1.7~\cite{gr00tn1_2025} pairs a frozen 16-layer causal VLM (\texttt{Cosmos-Reason2-2B} / Qwen3-VL, image tokens preceding text) with four bidirectional \texttt{vl\_self\_attention} layers ($L_1$--$L_4$) and a 32-layer \texttt{AlternateVLDiT} action head.
We evaluate the public Apache-2.0 LeRobot 0.6.1 checkpoint \texttt{nvidia/gr00t17-lerobot-libero\_10-640} ($n_{\text{action\_steps}}{=}16$, DiT horizon 40), which reaches 179/200 (89.50\%, Wilson 95\% CI $[84.48, 93.03]$) on standard LIBERO-10 as an engine sanity check (model card reports no score; distinct from native Isaac-GR00T's published 94.35\% and not claimed as a reproduction of it).
Probing all ten referring scenes (inits 0--39, $n_{\text{neg}}{=}200$) provides within-model causal evidence for our Type~B$\to$A hypothesis: before bidirectional attention ($L_0$), the image-token instruction difference is identically zero and the 2-class probe sits at exact chance (0.5000 on both color and object scenes); after bidirectional layers, image readability rises non-monotonically and peaks at mid-layers, with color \texttt{bb\_img} mean (worst-fold) accuracy $L_0$: 0.500 (0.500) $\to$ $L_1$: 0.715 (0.581) $\to$ $L_2$: 0.819 (0.756, all negative controls in $0.50{\pm}0.03$) $\to$ $L_3$: 0.744 (0.638, negative controls pass) $\to$ $L_4$: 0.777 (0.594) and object \texttt{bb\_img} peaking at $L_3$: 0.700 (0.656).
(Because $L_0$ text tokens have already passed 16 causal VLM layers attending to images, text-control deltas are not cross-comparable with \pizerofive{}, and $8{\times}8$ base-camera difference maps are not quantified by spatial IoU.)
In closed-loop color dev rollouts (inits 50--59, 8 conditions $\times$ 120 $= 960$ episodes), unsteered GR00T~N1.7 exhibits an absolute $-y$ bias (41/120 = 34.2\% named, 41 other, 38 empty, 0/82 $+y$ picks), and single-layer $L_4$ image write-back across $r{\in}\{0.15, 0.30, 0.45, 0.75\}$ (35.0\%, 31.7\%, 32.5\%, 29.2\%), text-preserving \texttt{keep\_txt} at $r{=}0.45$ (30.8\%), and matched-receiver random controls (36.7\%, 32.5\%) yields zero $+y$ flips in every condition (all paired CIs vs.\ unsteered and matched random cross zero, while raising empty rate from 31.7\% to 40.8\% and median steps from 81.5 to 152.5).
We therefore stop at Stage~1 (no held-out evaluation) and record this strictly as a single-layer $L_4$ boundary on the LeRobot \texttt{libero\_10} checkpoint; interventions at peak layers $L_2/L_3$, text tokens, or inside \texttt{AlternateVLDiT} remain untested.

\section{Type B: the instruction stays in the text}
\label{app:typeB}
In type-B models the instruction and the scene meet in the text tokens, which attend to the image tokens, and the action expert reads those rows: the text-token probe reads the target at 0.66--1.00 while the image tokens stay at 0.50--0.54 (\cref{tab:family}).
Where the break is earlier, the same idea does not carry over.
We do not run the write-back on SmolVLA's image tokens: it breaks earlier than \pizerofive{} (\cref{sec:diag:family}), and a probe on its image tokens reads the target near chance, so we test the only stream that carries the instruction, the text.
There the policy's own instruction difference, written toward the named mug, does not move the first action toward it at 1, 4, or 16 times its natural size (the mean shift is never positive).
A direction that does move it is a linear probe's axis in the text keys and values; the probe is trained with labels on calibration states, and at test time its sign comes from the policy's own readout at each call, not from the target: it turns 94.2\% of first chunks toward the named mug, vs.\ 50.0\% unsteered.
But in closed loop the policy then picks up nothing in 92.5\% of episodes, and the named-object rate falls from 34.2\% (unsteered in this run; 33.3\% in \cref{tab:family}) to 4.2\%.
A random direction of the same size gives the same collapse (3.3\%), and so does the ground-truth sign (6.7\%), so the failure is not the sign: at the size chosen on calibration states to move the first action (16 natural units), writing the text stream breaks the closed loop; smaller sizes were not run in closed loop.
Two other ways to push the text stream, rotating its keys and values toward the probe direction at fixed norm and biasing the action expert's attention toward the instruction tokens, leave the first action unmoved (50.0\% and 50.8\% of first chunks toward the named mug) and pick the named mug less often than the unsteered policy (25.8\% and 0.8\%; exploratory).
Shrinking the write at each call until the action chunk moves no farther than switching the instruction naturally moves it (halving from 16 units; threshold set on calibration states; DIRECTER~\cite{kang2026enhancing} similarly weakens steering in LLMs, by halving the number of steered layers until a token-probability check passes), with the sign either re-read at each call or locked to the first call's readout for the whole episode, moves the first action (65.8\% of first chunks toward the named mug in both) and cuts wrong picks from 32 to 17 and 13 of 120, but the named-object rate does not rise significantly (41, 47 and 50 of 120; locked minus re-read $+2.5$ points, 95\% CI $[-4.2, +9.2]$; exploratory): the arm more often stops between the two candidates (47, 56 and 57 episodes with no pick).

%% file: sec/supp.tex
\section{Scenes, instructions and neutral prompts}
\label{supp:neutral}
\paragraph{Two-object scenes.}
Each of the ten scenes of \cref{sec:diag} has two candidate objects, one instruction per object ($l_a$, $l_b$) and one neutral prompt $l_0$ that is used for both instructions of the scene.
The instructions differ only in the words that name the object, and $l_0$ replaces them with the category that both objects share (\cref{tab:supp-scenes}).
The six color scenes are three pairs of mugs in two layouts each, and the four object scenes are two pairs of grocery items in two layouts each; the two layouts of a pair swap the positions of the two objects and use the same strings.

\begin{table*}[t]
\centering
\caption{\textbf{The ten two-object scenes.} Each row is two scenes (two layouts of the same objects). The goal is the plate for mugs and the basket for grocery items.}
\label{tab:supp-scenes}
\footnotesize
\setlength{\tabcolsep}{4pt}
\begin{tabular}{@{}lp{3.0cm}p{4.3cm}p{4.3cm}p{3.6cm}@{}}
\toprule
 Group & Candidates & Instruction $l_a$ & Instruction $l_b$ & Neutral prompt $l_0$ \\
\midrule
Color & white mug, yellow-and-white mug & put the white mug on the plate & put the yellow and white mug on the plate & put the mug on the plate \\
Color & white mug, red mug & put the white mug on the plate & put the red mug on the plate & put the mug on the plate \\
Color & yellow-and-white mug, red mug & put the yellow and white mug on the plate & put the red mug on the plate & put the mug on the plate \\
Object & alphabet soup, cream cheese & pick up the alphabet soup and place it in the basket & pick up the cream cheese and place it in the basket & pick up the object and place it in the basket \\
Object & tomato sauce, butter & pick up the tomato sauce and place it in the basket & pick up the butter and place it in the basket & pick up the object and place it in the basket \\
\bottomrule
\end{tabular}
\end{table*}

\paragraph{LIBERO-CF.}
For the 15 CF-Spatial tasks (\cref{app:liberocf}) the neutral prompt is derived from the task's instruction by a fixed rule that was written before running: for the bowl tasks it removes the phrase that locates the bowl, and for the cookie-box and ramekin tasks it replaces the object's name with ``object'' (\cref{tab:supp-cf}).

\begin{table*}[t]
\centering
\caption{\textbf{CF-Spatial instructions and neutral prompts.} Tasks are numbered 1--15 in the order of the suite.}
\label{tab:supp-cf}
\footnotesize
\setlength{\tabcolsep}{4pt}
\begin{tabular}{@{}lp{7.6cm}p{6.2cm}@{}}
\toprule
Tasks & Instruction $l$ & Neutral prompt $l_0$ \\
\midrule
1, 3, 4, 8, 9 & pick up the cookie box and place it on the plate & pick up the object and place it on the plate \\
2, 5, 6, 11, 15 & pick up the ramekin and place it on the plate & pick up the object and place it on the plate \\
7 & pick up the black bowl on the cookie box and place it on the plate & pick up the black bowl and place it on the plate \\
10 & pick up the black bowl next to the ramekin and place it on the plate & pick up the black bowl and place it on the plate \\
12 & pick up the black bowl next to the plate and place it on the plate & pick up the black bowl and place it on the plate \\
13, 14 & pick up the black bowl on the wooden cabinet and place it on the plate & pick up the black bowl and place it on the plate \\
\bottomrule
\end{tabular}
\end{table*}

\paragraph{LIBERO-CF Object and OOD.}
For the 10 CF-Object tasks and 15 CF-OOD tasks (\cref{app:liberocf}), the neutral prompt replaces the target object name with ``object'' via the same deterministic rule written before running: all 10 CF-Object tasks (\emph{``pick up the $\langle$item$\rangle$ and place it in the basket''}, where $\langle$item$\rangle \in \{$cream cheese, butter, tomato sauce, salad dressing, milk, bbq sauce, ketchup, orange juice, alphabet soup, chocolate pudding$\}$) map to \emph{``pick up the object and place it in the basket''}, and all 15 CF-OOD tasks (\emph{``pick up the $\langle$item$\rangle$ and place it on the plate''}, three scenes each for $\langle$item$\rangle \in \{$coke can, cup, beer, apple, banana$\}$) map to \emph{``pick up the object and place it on the plate''}.

\paragraph{Original LIBERO four suites.}
For the 40-task side-effect evaluation (\cref{app:cost}), all 10 LIBERO-Spatial tasks share the neutral prompt \emph{``pick up the black bowl and place it on the plate''} (stripping the spatial phrase locating the bowl), and all 10 LIBERO-Object tasks share \emph{``pick up the object and place it in the basket''} (replacing each of the 10 grocery item names above with ``object''). \Cref{tab:supp-libero4-neutral} lists the exact $(l, l_0)$ pairs for all 10 LIBERO-Goal and 10 LIBERO-10 tasks; LIBERO-Goal task~7 (\emph{``turn on the stove''}) has no referring modifier, so $l_0 = l$ and all conditions execute unsteered.

\begin{table*}[t]
\centering
\caption{\textbf{Original LIBERO-Goal and LIBERO-10 instructions and neutral prompts} (0-indexed task IDs matching \cref{app:cost}; LIBERO-Spatial and LIBERO-Object use single shared neutral prompts given in text).}
\label{tab:supp-libero4-neutral}
\scriptsize
\setlength{\tabcolsep}{4pt}
\begin{tabular}{@{}clp{6.8cm}p{6.2cm}@{}}
\toprule
Suite & ID & Instruction $l$ & Neutral prompt $l_0$ \\
\midrule
Goal & 0 & open the middle drawer of the cabinet & open the drawer of the cabinet \\
Goal & 1 & put the bowl on the stove & put the object on the stove \\
Goal & 2 & put the wine bottle on top of the cabinet & put the object on top of the cabinet \\
Goal & 3 & open the top drawer and put the bowl inside & open the drawer and put the object inside \\
Goal & 4 & put the bowl on top of the cabinet & put the object on top of the cabinet \\
Goal & 5 & push the plate to the front of the stove & push the object to the front of the stove \\
Goal & 6 & put the cream cheese in the bowl & put the object in the bowl \\
Goal & 7 & turn on the stove & turn on the stove \emph{($l_0{=}l$, unsteered)} \\
Goal & 8 & put the bowl on the plate & put the object on the plate \\
Goal & 9 & put the wine bottle on the rack & put the object on the rack \\
\midrule
LIBERO-10 & 0 & put both the alphabet soup and the tomato sauce in the basket & put both the objects in the basket \\
LIBERO-10 & 1 & put both the cream cheese box and the butter in the basket & put both the objects in the basket \\
LIBERO-10 & 2 & turn on the stove and put the moka pot on it & turn on the stove and put the object on it \\
LIBERO-10 & 3 & put the black bowl in the bottom drawer of the cabinet and close it & put the object in the drawer of the cabinet and close it \\
LIBERO-10 & 4 & put the white mug on the left plate and put the yellow and white mug on the right plate & put the object on the plate and put the object on the plate \\
LIBERO-10 & 5 & pick up the book and place it in the back compartment of the caddy & pick up the object and place it in the compartment of the caddy \\
LIBERO-10 & 6 & put the white mug on the plate and put the chocolate pudding to the right of the plate & put the object on the plate and put the object to the right of the plate \\
LIBERO-10 & 7 & put both the alphabet soup and the cream cheese box in the basket & put both the objects in the basket \\
LIBERO-10 & 8 & put both moka pots on the stove & put both objects on the stove \\
LIBERO-10 & 9 & put the yellow and white mug in the microwave and close it & put the object in the microwave and close it \\
\bottomrule
\end{tabular}
\end{table*}

\section{Write size}
\label{supp:dose}
\Cref{app:dose} gives the window in $r$ and its confirmation on further initial states. This section gives the comparison with a fixed multiplier, the sweep in $r$ at the sizes we used, and the multipliers $s_t$ that the fixed size produces.

\paragraph{Fixed multiplier.}
We replace $s_t$ of \cref{eq:write} by a constant $s\in\{1,2,4,8\}$ applied to the instruction-minus-neutral difference, with the same site and schedule (\cref{tab:supp-mult}).
On color scenes $s=4$ is best (90.8\%) and $s=8$ already leaves 19.2\% of the episodes with nothing picked; on object scenes $s=2$ is best (85.0\%), $s=4$ leaves 46.3\% with nothing picked, and $s=8$ almost all.
A second set of initial states gives the same picture at $s=4$ (color 85.0\%, object 43.8\%).
The natural difference is larger on object scenes: the median over episodes of its key RMS (itself a median over layers) at the first call is 0.226 on object scenes and 0.082 on color scenes, so the same multiplier writes a larger absolute difference there.

\begin{table}[t]
\centering
\caption{\textbf{A fixed multiplier works on one group and overshoots the other.} Named / other / nothing picked (\%) when the instruction-minus-neutral difference is amplified by a constant $s$ (initial states 40--49; color 120, object 80 episodes per row).}
\label{tab:supp-mult}
\footnotesize
\setlength{\tabcolsep}{3pt}
\resizebox{\linewidth}{!}{%
\begin{tabular}{lcc}
\toprule
Condition & Color & Object \\
\midrule
Neutral prompt, nothing written & 50.0 / 50.0 / 0.0 & 50.0 / 50.0 / 0.0 \\
$s=1$ & 50.0 / 50.0 / 0.0 & 81.3 / 17.5 / 1.3 \\
$s=2$ & 51.7 / 48.3 / 0.0 & \textbf{85.0} / 15.0 / 0.0 \\
$s=4$ & \textbf{90.8} / 5.0 / 4.2 & 41.3 / 12.5 / 46.3 \\
$s=8$ & 80.8 / 0.0 / 19.2 & 2.5 / 0.0 / 97.5 \\
\bottomrule
\end{tabular}}
\end{table}

\paragraph{Fixed size.}
\Cref{tab:supp-r} lists the sizes we ran on color and object scenes.
On the development states $r=0.45$ is 12.5 points above $r=0.33$ on color scenes (paired, 95\% CI $[+5.0, +20.0]$) and 2.5 points below it on object scenes ($[-8.7, +3.7]$).
On the held-out states $r=0.55$ is 10.0 points below $r=0.45$ on color scenes ($[-18.3, -1.7]$) and 11.3 points below on object scenes ($[-18.8, -2.5]$), in both by picking nothing rather than picking the other object.
On the held-out states, $r=0.45$ gave 85.8\%, 89.2\% and 91.7\% in repeated runs of the same setting on the same states (four runs, three distinct values; \cref{supp:stats}).

\begin{table*}[t]
\centering
\caption{\textbf{Write size $r$ at the sizes we ran.} Named / other / nothing picked (\%); color 120, object 80 episodes per row, except the neutral prompt and random rows of the held-out states, which are 60 and 40 distinct episodes counted for both instructions. Development states are 50--59, held-out states 60--69. ``--'': not run. $^\dagger$The controls run (inits 60--69) of \cref{tab:main}. $^\ddagger$Second run of the same setting.}
\label{tab:supp-r}
\small
\setlength{\tabcolsep}{6pt}
\begin{tabular}{llcc}
\toprule
$r$ & Initial states & Color & Object \\
\midrule
0.15 & held-out & 52.5 / 43.3 / 4.2 & -- \\
0.25 & held-out & 68.3 / 24.2 / 7.5 & -- \\
0.33 & development & 81.7 / 10.8 / 7.5 & 86.3 / 12.5 / 1.3 \\
0.33 & held-out & 84.2 / 9.2 / 6.7 & -- \\
0.45 & development & \textbf{94.2} / 0.0 / 5.8 & 83.8 / 11.3 / 5.0 \\
0.45$^\dagger$ & held-out & \textbf{89.2} / 0.0 / 10.8 & 83.8 / 13.8 / 2.5 \\
0.45$^\ddagger$ & held-out & \textbf{91.7} / 0.0 / 8.3 & -- \\
0.55 & held-out & 79.2 / 0.0 / 20.8 & 72.5 / 12.5 / 15.0 \\
0.65 & held-out & 70.0 / 0.8 / 29.2 & -- \\
0.80 & held-out & 52.5 / 0.0 / 47.5 & -- \\
\midrule
Random, 0.45 & held-out & 50.0 / 50.0 / 0.0 & 50.0 / 50.0 / 0.0 \\
Neutral prompt only & held-out & 50.0 / 50.0 / 0.0 & 50.0 / 50.0 / 0.0 \\
\bottomrule
\end{tabular}
\end{table*}

\paragraph{The multipliers that the fixed size produces.}
With $s_t=r/m_t$ the multiplier follows the natural difference, so it differs between groups and between calls (\cref{tab:supp-s}).
At $r=0.45$ the middle half of the 2\,828 calls on color scenes lies between $\times$5.7 and $\times$9.9, the median is $\times$7.2, and the 5th to 95th percentile spans $\times$4.6 to $\times$13.1; on object scenes the median is $\times$2.6 (1\,469 calls).
The first call has a smaller multiplier than the episode as a whole (median first-call $s_t$ 5.5 on color scenes and 2.0 on object scenes), and the natural difference is smaller on later calls (median over episodes of its key RMS on color scenes: 0.082 at the first call, 0.065 averaged over calls).

\begin{table*}[t]
\centering
\caption{\textbf{Per-call multiplier $s_t$ at a fixed write size} (all inference calls of the held-out runs, inits 60--69). Percentiles of $s_t$; $s_t$ is not capped.}
\label{tab:supp-s}
\small
\setlength{\tabcolsep}{6pt}
\begin{tabular}{llrrrrrrrr}
\toprule
Scenes & $r$ & Calls & Min & 5\% & 25\% & 50\% & 75\% & 95\% & Max \\
\midrule
Color & 0.45 & 2828 & 3.1 & 4.6 & 5.7 & 7.2 & 9.9 & 13.1 & 17.3 \\
Color & 0.55 & 3350 & 3.6 & 5.6 & 7.1 & 9.4 & 12.4 & 15.9 & 20.4 \\
Object & 0.45 & 1469 & 1.5 & 1.8 & 2.2 & 2.6 & 3.0 & 3.6 & 4.5 \\
Object & 0.55 & 1804 & 1.8 & 2.2 & 2.7 & 3.2 & 3.7 & 4.4 & 5.5 \\
\bottomrule
\end{tabular}
\end{table*}

\section{Write site}
\label{supp:site}
\begin{figure*}[t]
\centering
\includegraphics[width=0.68\linewidth]{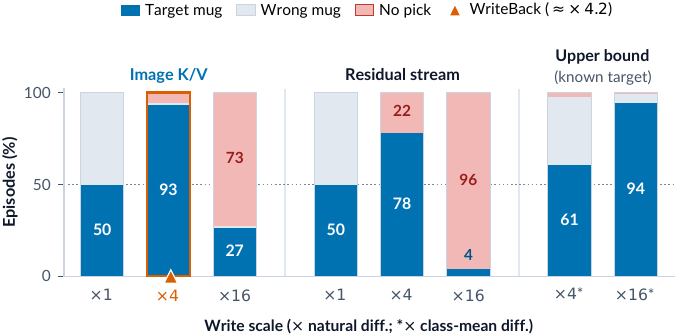}
\caption{\textbf{Causal amplification across write sites confirms the instruction is present in image K/V but too weak} ($n{=}120$ color episodes; Target mug: mug indicated by the written direction; Wrong mug: the other mug; No pick: neither). Adding the competing-instruction difference into Image K/V (inits 40--49) keeps $\times 1$ at $50\%$, flips picks to $93\%$ at $\times 4$, and yields $73\%$ no pick at $\times 16$ (triangle: \oursname{} at $r{=}0.45$, $\approx\times 4.2$ in competing-instruction diff.\ units, vs.\ median $s_t{=}6.7\times$ in neutral-prompt units); the all-layer residual stream collapses earlier ($78\%$ target / $22\%$ no pick at $\times 4$; $96\%$ no pick at $\times 16$). As a privileged upper-bound reference (known target, inits 50--59), adding $\times 4^*$ or $\times 16^*$ of the dataset class-mean K/V difference with the ground-truth target side reaches $61\%$ and $94\%$ (\cref{tab:supp-site}).}
\label{fig:supp-site}
\end{figure*}

We compare the sites with the ground-truth-signed direction of \cref{sec:method}, which removes the question of whether the policy's own difference carries the right sign.
The direction is the same kind of object at both sites: per layer, half the difference of the mean keys and values between the two target positions, taken over the image tokens for the image site and over the valid text-token rows for the text site, and written into the keys and values of every layer at 4 and 16 times its unit size (\cref{tab:supp-site}).
At 16 times its size the image site picks the named mug in 99.2\% of the episodes and the text site in 77.5\%; at 4 times, 60.8\% and 50.8\%.
A random direction of the same size changes nothing at either site (50.0\%), so the gain at each site is the paired difference to it: $+49.2$ points at the image site and $+27.5$ at the text site at 16 times.
The text site also leaves more episodes with nothing picked (6.7\% against 0.0\%).
With the policy's own difference to the other instruction amplified instead of the ground-truth direction, the order is the same: at the image site, $\times4$ makes the policy pick the other instruction's object in 93.3\% of the episodes, while at the text site $\times16$ does so in 4.2\% and leaves 95.0\% with nothing picked (\cref{fig:supp-site}).

\begin{table*}[t]
\centering
\caption{\textbf{Writing the keys and values at the image site and at the text site} (color scenes, 120 episodes per row, all layers). Target picked: the mug the written direction points to (\%). Paired: difference to a random direction of the same size, 95\% CI (exploratory). ``--'': not run.}
\label{tab:supp-site}
\small
\setlength{\tabcolsep}{5pt}
\begin{tabular}{llccccc}
\toprule
Written direction & Site & Size & States & Target picked & Nothing picked & Paired \\
\midrule
Ground-truth sign & image & $\times4$ & 40--49 & 60.8 & 2.5 & $+10.8$ [$+5.8$, $+15.8$] \\
 & image & $\times16$ & 40--49 & \textbf{99.2} & 0.0 & $+49.2$ [$+47.5$, $+50.0$] \\
 & text & $\times4$ & 40--49 & 50.8 & 0.0 & $+0.8$ [$0.0$, $+2.5$] \\
 & text & $\times16$ & 40--49 & 77.5 & 6.7 & $+27.5$ [$+20.8$, $+33.3$] \\
 & image & $\times4$ & 50--59 & 60.8 & 2.5 & -- \\
 & image & $\times16$ & 50--59 & 94.2 & 0.8 & -- \\
Random, same size & image / text & $\times4$, $\times16$ & 40--49 & 50.0 & 0.0 & -- \\
\midrule
Other instruction & image & $\times1$ & 40--49 & 50.0 & 0.0 & -- \\
 & image & $\times4$ & 40--49 & \textbf{93.3} & 5.8 & -- \\
 & image & $\times16$ & 40--49 & 26.7 & 72.5 & -- \\
 & text & $\times1$ & 40--49 & 50.0 & 0.0 & -- \\
 & text & $\times16$ & 40--49 & 4.2 & 95.0 & -- \\
\bottomrule
\end{tabular}
\end{table*}

\paragraph{Late layers, values only.}
Writing only the values of the last six of the 18 layers (layers 12--17, keys unchanged) with our write gives 67.5\% on color scenes at $r=0.45$ and 75.8\% at $r=0.90$, against 94.2\% for keys and values at all layers (\cref{tab:supp-late}); the all-layer write is 26.7 points higher than the late-layer one at $r=0.45$ (paired $[+19.2, +34.2]$).
On object scenes the three settings are within 8.8 points of each other and the paired difference of the late-layer write to the all-layer write at $r=0.45$ is $-2.5$ points ($[-10.0, +3.7]$).

\begin{table*}[t]
\centering
\caption{\textbf{Late-layer values against all layers} (development states 50--59; color 120, object 80 episodes per row). Named / other / nothing picked (\%).}
\label{tab:supp-late}
\small
\setlength{\tabcolsep}{6pt}
\begin{tabular}{lcc}
\toprule
Write & Color & Object \\
\midrule
Keys and values, all layers, $r=0.45$ & \textbf{94.2} / 0.0 / 5.8 & 83.8 / 11.3 / 5.0 \\
Values, layers 12--17, $r=0.45$ & 67.5 / 27.5 / 5.0 & 81.3 / 16.3 / 2.5 \\
Values, layers 12--17, $r=0.90$ & 75.8 / 15.8 / 8.3 & 75.0 / 11.3 / 13.8 \\
\bottomrule
\end{tabular}
\end{table*}

\section{Statistics}
\label{supp:stats}
\paragraph{Intervals.}
Rates are given with Wilson 95\% intervals.
A difference between two conditions is paired: both conditions run the same scene, instruction and initial state.
Its interval is a cluster bootstrap over the (scene, initial state) pairs, with both instructions of a pair in the same cluster: 60 clusters for color scenes, 40 for object scenes, 10\,000 resamples, a fixed seed, and percentile limits of the ratio of summed differences to summed episodes.
The runs of other checkpoints and the sweeps use the same procedure (\cref{sec:exp:models}); the first-call ablation and the SmolVLA runs resample the initial states within each scene with 2\,000 resamples, the LIBERO-Spatial run resamples the episodes within each task with 2\,000 resamples, and the CF-Spatial runs resample the 15 tasks and then the episodes within each drawn task with 10\,000 resamples, so their intervals include the variation between tasks.
Intervals do not include the variation between repeated runs of one condition on the same states: for $r=0.45$ on the held-out color states, four runs gave 103, 107, 110 and 110 of 120 episodes (85.8\%, 89.2\%, 91.7\%, 91.7\%, up to 5.8 points spread), and cross-GPU runs (A40 vs.\ A100) differ on 20 of 120 episodes.

\paragraph{Corrections and what was fixed in advance.}
Three comparisons of the main result were fixed before the held-out run, each with a bound on its interval: ours against the unsteered policy on color scenes (lower bound above zero), ours against the random direction on color scenes (lower bound above zero), and ours against the unsteered policy on object scenes (lower bound above $-10$ points).
With Bonferroni correction for three comparisons their intervals are 98.33\%: $+39.2$ points $[+32.5, +45.0]$ on color scenes for both color comparisons, and $0.0$ $[-7.5, +7.5]$ on object scenes, so all three bounds hold.
A fourth criterion, that ours picks nothing in at most 10\% of the episodes in each group, was not met on color scenes (10.8\%; object scenes 2.5\%), so the registered decision rule as a whole was not met.
The comparisons with action guidance (four, \cref{app:main}) and the check of the write-size window (four, \cref{app:dose}) were also fixed in advance, at 98.75\%.
Every other difference, including all ablations, the other checkpoints, LIBERO-Spatial and LIBERO-CF, is exploratory and given at 95\% without correction.

\paragraph{Full interval table.}
\Cref{tab:supp-ci-main} lists every condition of \cref{tab:main} that is run on the held-out states with its Wilson interval and its paired difference to the unsteered policy; \cref{tab:supp-ci-cfg} lists the guidance comparison on its separate run, and \cref{tab:supp-ci-libero} the LIBERO runs.
All differences are in percentage points.
The prompt rewrites and the ground-truth-signed direction of \cref{tab:main} were run on the development states and are in \cref{tab:supp-dev}.

\begin{table*}[t]
\centering
\caption{\textbf{Controls run on held-out states (inits 60--69).} Wilson 95\% interval of the named-object rate, and paired difference to the unsteered policy with its 95\% cluster-bootstrap interval (percentage points). Color 120, object 80 episodes; for the neutral prompt and random rows 60 and 40 distinct episodes are counted for both instructions.}
\label{tab:supp-ci-main}
\small
\setlength{\tabcolsep}{5pt}
\begin{tabular}{lcccc}
\toprule
 & \multicolumn{2}{c}{Color} & \multicolumn{2}{c}{Object} \\
\cmidrule(lr){2-3}\cmidrule(lr){4-5}
Method & $k/n$ [Wilson] & vs.\ unsteered & $k/n$ [Wilson] & vs.\ unsteered \\
\midrule
Unsteered & 60/120 [41.2, 58.8] & -- & 67/80 [74.2, 90.3] & -- \\
Neutral prompt only & 60/120 [41.2, 58.8] & $0.0$ [$0.0$, $0.0$] & 40/80 [39.3, 60.7] & $-33.8$ [$-41.2$, $-26.3$] \\
Random, same size & 60/120 [41.2, 58.8] & $0.0$ [$0.0$, $0.0$] & 40/80 [39.3, 60.7] & $-33.8$ [$-41.2$, $-26.3$] \\
\textbf{\oursname{}}, $r=0.45$ & 107/120 [82.3, 93.6] & $+39.2$ [$+34.2$, $+44.2$] & 67/80 [74.2, 90.3] & $0.0$ [$-6.2$, $+6.2$] \\
\oursname{}, $r=0.55$ & 95/120 [71.1, 85.5] & $+29.2$ [$+20.8$, $+36.7$] & 58/80 [61.9, 81.1] & $-11.3$ [$-18.8$, $-3.7$] \\
\bottomrule
\end{tabular}
\end{table*}

\begin{table*}[t]
\centering
\caption{\textbf{Guidance comparison, separate run on the same held-out states (inits 60--69) and noise.} Wilson 95\% interval, paired difference to the unsteered policy (95\%), and ours minus the method (98.75\%, four comparisons fixed in advance; in the unsteered row, ours minus unsteered at 95\%); percentage points. Color 120, object 80 episodes. $^\ast$Guidance on the final action chunks of two denoising runs, as in~\cite{liberocf}; a later registered run with its own four comparisons (\cref{app:cfg}).}
\label{tab:supp-ci-cfg}
\small
\setlength{\tabcolsep}{5pt}
\begin{tabular}{llccc}
\toprule
 & Method & $k/n$ [Wilson] & vs.\ unsteered & \oursname{} $-$ method \\
\midrule
Color & Unsteered & 60/120 [41.2, 58.8] & -- & $+41.7$ [$+35.8$, $+46.7$] \\
 & Guidance, empty ($w{=}1.5$) & 72/120 [51.1, 68.3] & $+10.0$ [$+5.0$, $+15.0$] & $+31.7$ [$+22.5$, $+40.0$] \\
 & Guidance, other ($w{=}3$) & 89/120 [65.7, 81.2] & $+24.2$ [$+18.3$, $+30.8$] & $+17.5$ [$+7.5$, $+27.5$] \\
 & Final-chunk, empty ($w{=}0.5$)$^\ast$ & 62/120 [42.8, 60.4] & $+1.7$ [$0.0$, $+4.2$] & $+40.0$ [$+32.5$, $+46.7$] \\
 & Final-chunk, other ($w{=}0.5$)$^\ast$ & 63/120 [43.6, 61.2] & $+2.5$ [$0.0$, $+5.8$] & $+39.2$ [$+31.7$, $+45.8$] \\
 & \textbf{\oursname{}}, $r=0.45$ & 110/120 [85.3, 95.4] & $+41.7$ [$+35.8$, $+46.7$] & -- \\
\midrule
Object & Unsteered & 63/80 [68.6, 86.3] & -- & $+2.5$ [$-5.0$, $+8.8$] \\
 & Guidance, empty ($w{=}1.5$) & 68/80 [75.6, 91.2] & $+6.3$ [$-2.5$, $+15.0$] & $-3.8$ [$-15.0$, $+7.5$] \\
 & Guidance, other ($w{=}3$) & 56/80 [59.2, 78.9] & $-8.8$ [$-20.0$, $+1.3$] & $+11.3$ [$-1.3$, $+25.0$] \\
 & Final-chunk, empty ($w{=}0.5$)$^\ast$ & 69/80 [77.0, 92.1] & $+7.5$ [$+1.3$, $+13.8$] & $-5.0$ [$-13.8$, $+3.8$] \\
 & Final-chunk, other ($w{=}0.5$)$^\ast$ & 64/80 [70.0, 87.3] & $+1.3$ [$-7.5$, $+10.0$] & $+1.3$ [$-10.0$, $+12.5$] \\
 & \textbf{\oursname{}}, $r=0.45$ & 65/80 [71.3, 88.3] & $+2.5$ [$-5.0$, $+8.8$] & -- \\
\bottomrule
\end{tabular}
\end{table*}

\begin{table*}[t]
\centering
\caption{\textbf{LIBERO and LIBERO-CF runs} (\pizerofive{}; exploratory, 95\%). $k/n$ with Wilson interval, and the paired difference of \oursname{} to the unsteered policy (percentage points). LIBERO-Spatial here is the earlier single-suite non-native run (including neutral-prompt-only ablation; full four-suite native results in \cref{tab:libero4}). Bootstrap levels: within-task episodes (2,000 resamples) for Spatial, CF-Object, and CF-OOD; two-stage tasks-then-episodes (10,000 resamples) for CF-Spatial. Instr.: named object; Train: object of the original task (\cref{tab:liberocf}; inferred for CF-Object/OOD per \cref{app:liberocf}).}
\label{tab:supp-ci-libero}
\small
\setlength{\tabcolsep}{5pt}
\begin{tabular}{llccc}
\toprule
 & Measure & Unsteered & \oursname{} & \oursname{} $-$ unsteered \\
\midrule
LIBERO-Spatial & Success & 490/500 [96.4, 98.9] & 478/500 [93.4, 97.1] & $-2.4$ [$-4.6$, $-0.2$] \\
(earlier non-native) & Neutral prompt only & 397/500 [75.6, 82.7] & -- & $-18.6$ [$-21.8$, $-15.6$] \\
\midrule
CF-Spatial & Instr.: success & 173/750 [20.2, 26.2] & 228/750 [27.2, 33.8] & $+7.3$ [$+1.6$, $+14.0$] \\
(15 tasks $\times$ 50) & Instr.: grounding & 289/750 [35.1, 42.1] & 338/750 [41.5, 48.6] & $+6.5$ [$+1.3$, $+12.3$] \\
 & Train: success & 445/750 [55.8, 62.8] & 385/750 [47.8, 54.9] & $-8.0$ [$-16.0$, $-0.8$] \\
 & Train: grounding & 473/750 [59.6, 66.4] & 435/750 [54.4, 61.5] & $-5.1$ [$-12.0$, $+1.2$] \\
\midrule
CF-Object & Instr.: success & 24/500 [3.2, 7.0] & 80/500 [13.0, 19.5] & $+11.2$ [$+9.0$, $+13.8$] \\
(10 tasks $\times$ 50) & Instr.: grounding & 54/500 [8.4, 13.8] & 138/500 [23.9, 31.7] & $+16.8$ [$+13.6$, $+20.0$] \\
 & Train: success (inferred) & 335/500 [62.8, 71.0] & 253/500 [46.2, 55.0] & -- \\
 & Train: grounding (inferred) & 351/500 [66.0, 74.0] & 283/500 [52.2, 60.9] & -- \\
\midrule
CF-OOD & Instr.: success & 47/750 [4.7, 8.2] & 166/750 [19.3, 25.2] & $+15.9$ [$+13.1$, $+18.7$] \\
(15 tasks $\times$ 50) & Instr.: grounding & 154/750 [17.8, 23.6] & 329/750 [40.4, 47.4] & $+23.3$ [$+19.9$, $+26.8$] \\
 & Train: success (inferred) & 529/750 [67.2, 73.7] & 293/750 [35.6, 42.6] & -- \\
 & Train: grounding (inferred) & 553/750 [70.5, 76.8] & 342/750 [42.1, 49.2] & -- \\
\bottomrule
\end{tabular}
\end{table*}

\begin{table*}[t]
\centering
\caption{\textbf{Conditions of \cref{tab:main} that were run on development states} (50--59; color 120 episodes). Wilson 95\% interval and difference to the unsteered policy of the same states (paired, 95\%).}
\label{tab:supp-dev}
\small
\setlength{\tabcolsep}{6pt}
\begin{tabular}{lcc}
\toprule
Condition & $k/n$ [Wilson] & vs.\ unsteered \\
\midrule
Unsteered & 60/120 [41.2, 58.8] & -- \\
Prompt rewrite, repeat & 60/120 [41.2, 58.8] & $0.0$ [$0.0$, $0.0$] \\
Prompt rewrite, capitalize & 60/120 [41.2, 58.8] & $0.0$ [$0.0$, $0.0$] \\
Ground-truth-signed direction, $\times16$ & 113/120 [88.4, 97.1] & $+44.2$ [$+40.0$, $+47.5$] \\
\oursname{}, $r=0.45$ & 113/120 [88.4, 97.1] & $+44.2$ [$+40.0$, $+47.5$] \\
\bottomrule
\end{tabular}
\end{table*}

\section{Initial states per experiment}
\label{supp:inits}
Initial states are numbered within each scene or task.
Open-loop measurements use states 0--39, development uses 40--59 (20 per scene), and the held-out states are 60--69; 70--99 are used only for the experiments that name them below.
Episodes are per condition; ``--'': not run on that group.
\Cref{tab:supp-inits-a} covers the \pizerofive{} two-object experiments (color: six scenes $\times$ two instructions; object: four scenes $\times$ two instructions, so 12 and 8 episodes per state), and \cref{tab:supp-inits-b} everything else.
The development row for $r=0.45$ in \cref{tab:supp-inits-a} is the 94.2\% development row of \cref{tab:main}: 113 of 120 episodes on states 50--59.

\begin{table*}[t]
\centering
\caption{\textbf{Initial states and episodes per condition, \pizerofive{} two-object experiments.} The paper's result is named first; ``neutral prompt only'' and random rows of runs with a $\dagger$ are 60 and 40 distinct episodes counted for both instructions.}
\label{tab:supp-inits-a}
\footnotesize
\setlength{\tabcolsep}{5pt}
\begin{tabular}{@{}p{9.8cm}cccc@{}}
\toprule
Experiment & States & Color & Object & Group \\
\midrule
Other-instruction difference at $\times1$, $\times4$, $\times16$ (\cref{fig:supp-site}); copy of the other instruction & 40--49 & 120 & 80 & dev. \\
Residual stream at every layer (\cref{fig:supp-site}, \cref{tab:ablation}) & 40--49 & 120 & -- & dev. \\
Residual stream at one layer; image and text keys and values with the ground-truth sign (\cref{app:dose}, \cref{supp:site}) & 40--49 & 120 & 80 & dev. \\
Fixed multipliers; neutral-prompt difference $\times4$ (\cref{supp:dose}) & 40--49 & 120$^\dagger$ & 80$^\dagger$ & dev. \\
Ground-truth-signed direction (\cref{fig:supp-site}; \cref{tab:main}, \cref{tab:ablation}) & 50--59 & 120 & 80 & dev. \\
Prompt rewrites, repeat and capitalize (\cref{tab:main}) & 50--59 & 120 & -- & dev. \\
$r=0.33$, $0.45$ (\oursname{} on development states); late-layer values (\cref{tab:ablation}, \cref{supp:site}) & 50--59 & 120$^\dagger$ & 80$^\dagger$ & dev. \\
Choice of $w$ for action guidance (\cref{app:cfg}) & 50--59 & 120 & 80 & dev. \\
\midrule
\textbf{Fresh held-out states} (official native engine; \cref{tab:main}, \cref{app:main}) & 70--79 & 120 & 80 & fresh \\
Controls and paired guidance / PSG runs (\cref{tab:main}, \cref{app:main}) & 60--69 & 120$^\dagger$ & 80$^\dagger$ & held-out \\
First call only, and every call in the same run (\cref{tab:ablation}) & 60--69 & 120$^\dagger$ & -- & held-out \\
Write-size sweep (\cref{fig:dose}, \cref{supp:dose}) & 60--69 & 120 per $r$ & -- & held-out \\
Write-size window, five sizes (\cref{fig:evidence}, \cref{app:dose}) & 80--99 & 240 per $r$ & -- & further \\
\bottomrule
\end{tabular}
\end{table*}

\begin{table*}[t]
\centering
\caption{\textbf{Initial states and episodes per condition, other experiments.} States are benchmark initial states of the scene or task; per-group counts are episodes per condition (color unless stated). $r$ of \cref{tab:models} is chosen on a checkpoint's development states and evaluated on its held-out states.}
\label{tab:supp-inits-b}
\footnotesize
\setlength{\tabcolsep}{5pt}
\begin{tabular}{@{}p{8.8cm}p{2.9cm}p{4.6cm}@{}}
\toprule
Experiment & States & Episodes per condition \\
\midrule
\multicolumn{3}{@{}l}{\emph{Open-loop measurements}} \\
Linear probes, first action, attention (\cref{tab:family}, \cref{tab:typeA}) & 0--39 & 240 color, 160 object states per model; attention 40 per scene \\
\midrule
\multicolumn{3}{@{}l}{\emph{Closed loop, other models and single-mug test}} \\
Unsteered \pizero{}, SmolVLA (VLM frozen), MolmoAct2 (\cref{tab:family}) & 40--49 & 120 \\
Single mug on the preferred or other side, \pizerofive{} (\cref{sec:method}, \cref{app:failure}) & 40--49 & 60 per side and sentence \\
Text-stream writes on SmolVLA, closed loop (\cref{app:typeB}) & 40--49 & 120 \\
Threshold of the shrinking write and bias sweep of the attention variant (\cref{app:typeB}) & 0--9; 0--19 & -- \\
\midrule
\multicolumn{3}{@{}l}{\emph{Other checkpoints (\cref{tab:models}); development, then held-out}} \\
AlphaBrain: development, choice of $r$ & 50--59 & 120 color, 80 object \\
AlphaBrain: held-out & 70--79 & 120 color, 80 object \\
OpenVLA-OFT: development & 50--59 & 120 \\
OpenVLA-OFT: held-out & 60--69 & 120 \\
\pizero{} with a frozen VLM: development & 50--59 & 120 color, 80 object \\
\pizero{} with a frozen VLM: held-out & 60--69 & 120 color, 80 object \\
UD-VLA: development (post-RoPE \& Pre-RoPE scan) & 50--59 & 120 \\
UD-VLA: held-out (post-RoPE) & 60--69 & 120 \\
GR00T~N1.7: development ($L_4$ write-back scan, 8 conds.) & 50--59 & 120 \\
\midrule
\multicolumn{3}{@{}l}{\emph{LIBERO}} \\
LIBERO-Object reproduction (\cref{sec:diag}) & benchmark states & \pizerofive{}: 10 tasks $\times$ 20; \pizero{}, SmolVLA, MolmoAct2: 10 $\times$ 50 \\
LIBERO-10 sanity, GR00T~N1.7 (\cref{app:typeA}) & benchmark states & 200 (10 tasks $\times$ 20, LeRobot 0.6.1 checkpoint) \\
Original LIBERO four suites (\cref{app:cost}) & states 0--49 of each task & 2,000 (40 tasks $\times$ 50, native engine) \\
LIBERO-CF: Spatial / Object / OOD (\cref{app:liberocf}) & states 0--49 of each task & 750 / 500 / 750 (40 tasks $\times$ 50) \\
\bottomrule
\end{tabular}
\end{table*}